# TAPe for Video Scene Segmentation: A Controlled Comparison with Classical Encodings and Pretrained Vision Models under a Fixed HDBSCAN Protocol

*Sergey Kurinov, Alexey Upatov*

*Comexp Research Lab, TAPe + ML Project, Nizhniy Novgorod, Russia*

*Correspondence: tape@comexp.net | Project page: ml.comexp.net*

## Abstract

Detecting scene boundaries in video is a long-standing problem in video coding and video indexing. We study how the choice of frame representation affects unsupervised scene segmentation when everything else is held fixed. We encode the same film fragment (an episode of Interstellar) with TAPe (Theory of Active Perception) indices, seven classical encodings (histograms, Sobel, Canny, optical flow, HOG, structural similarity, FFT) and 13 families of pretrained image models (33 variants, including ViT and DINOv2), and cluster every encoding with the same HDBSCAN configuration. TAPe is computed on a single CPU core; all other methods use up to 16 cores. The TAPe index is built in 10-11 s, occupies under 1 MB, and is clustered in about 1.25 s. The closest pretrained competitor, DINOv2 ViT-B/14, needs 5,220 s on 16 cores to build its index (about 83,500 core-seconds), 10.1 MB of storage and 21.5 s to cluster, and produces noisy clusters on low-detail scenes. Classical encodings range from 6.5 MB to 51 GB and from 13 s to more than 10,000 s of clustering time. Scene quality was assessed by visual inspection of the resulting segmentations; on this criterion TAPe gave the most stable partition with the least noise. This paper complements our report on TAPe+ML v3.5 [1] by documenting the video experiment in full.

## 1. Introduction

- Video codecs save space by transmitting a reference frame (an IDR or I-frame, standardized in H.264 in 2003 [2]) and then only the changes relative to it. The open question is where to insert the next reference frame, that is, when a scene has changed. Approaches based on raw pixels, histograms and more elaborate mathematical measures exist, but they are either unstable or slow, and the problem is considered not fully solved even in the development of modern codecs such as AV1 [3].

- TAPe (Theory of Active Perception) describes visual information with structured elements (T-bits and their relations) rather than raw pixel values [1]. In [1] we reported a short summary of a video-scene experiment as a motivating result for the TAPe representation. The present paper gives the full protocol, the complete measurements for all encodings, and a discussion of what the experiment does and does not show.

  **Contributions:**

- A controlled protocol in which only the frame encoding varies; clustering algorithm, parameters and data are fixed.

- Complete measurements of index build time, clustering time, index size and parameter count for TAPe, seven classical encodings and 13 pretrained model families (33 variants).

- Analysis of failure modes of histograms, HOG and pretrained models on low-detail and motion-blurred frames, with a dedicated analysis of DINOv2.

- An explicit account of limitations: single video, no ground-truth boundaries, unequal hardware.

## 2. Related Work

Clustering. DBSCAN groups points by density and marks the rest as noise [4]; HDBSCAN is its hierarchical variant that removes the need to fix the neighbourhood radius (eps) [5]. Both are domain-agnostic: they operate on vectors, not on video.

Pretrained visual encoders. We use convolutional and transformer image models available in public libraries, including ConvNeXt [6], EfficientNetV2 [7], RegNet [8], Swin [9], ViT [10], Inception [11], DenseNet [12], ResNeXt [13], Wide ResNet [14], MobileNetV3 [15], ShuffleNet V2 [16] and MNASNet [17], as well as DINOv2 [18], a self-supervised model trained on 142 million images.

Classical encodings. Histograms, Sobel and Canny [19] edge maps, optical flow, HOG [20], structural similarity [21] and FFT features are standard tools in video analysis and are used here as baselines.

Positioning. We do not claim to rank the baselines against one another; the aim is to compare TAPe with each of them under identical clustering conditions.

## 3. Experimental Protocol

### 3.1. Data and Task

The input is one fragment of the film Interstellar (duration: 2 min 17 s, about 3290 frames at 24 fps, $1920 \times 1080$). Each frame is mapped to a vector by a given encoding; HDBSCAN then clusters the frames, and clusters are interpreted as scenes. Frames not assigned to any cluster are treated as noise.

### 3.2. TAPe Encoding

Frames are first reduced to a single channel using the NTSC luminance formula, $Y = 0.299R + 0.587G + 0.114B$, which is the convention of most video software including ffmpeg. The single-channel frame is converted to a TAPe index. The number of TAPe parameters is not disclosed; it is several orders of magnitude lower than for the baselines.

### 3.3. Clustering

HDBSCAN [5, 22] is used for all methods, because the neighbourhood radius eps cannot be set consistently across such different encodings (HDBSCAN selects it automatically). Shared parameters: min_cluster_size = 36 frames (1.5 s) and min_samples = 12 (0.5 s).

### 3.4. Baselines and Hardware

Classical encodings: histograms with 8, 16, 32, 64 bins (and 128 in the qualitative study); Sobel; Canny; optical flow; HOG; structural similarity; FFT. Pretrained models were run with their public weights and standard PyTorch preprocessing, and their embeddings were passed to HDBSCAN unchanged. The experiments ran on Intel Xeon E5-2697 CPUs. Baselines used 16 cores; TAPe used one core (with SIMD).

VGG16 features [23] were extracted in the same way and are reported in Table 1 as an additional baseline. Classical methods are implemented in OpenCV (cv2) [24] and C++; pretrained models in PyTorch [25]; scikit-learn and NumPy were used to feed HDBSCAN. Time spent producing plots and videos is excluded. Clustering time above 10,000 s was treated as a limit and reported as >10,000 s.

### 3.5. Metrics

We report (i) index build time, (ii) clustering time, (iii) index size, (iv) number of parameters (feature dimensionality times bytes per value for classical encodings; model parameters for pretrained networks), and (v) clustering quality. Quality (v) was assessed empirically by visually checking whether the scene boundaries and cluster membership were correct; it was not quantified. The goal is to compare how each representation behaves under the same unsupervised clustering. Index size is the number of frames times the number of features times bytes per feature (4 bytes for float32 embeddings).

## 4. Results

### 4.1. TAPe

TAPe obtains frame data in 10-11 s, clusters it in about 1.25 s, and produces an index smaller than 1 MB. It gave the cleanest scene boundaries and the least noise (Figure 1). Because TAPe values are correlated across frames and carry meaning, HDBSCAN did not need to revisit earlier frames to reassign them; each frame is assigned almost unambiguously to a single group. For comparison, loading 2 min and 17 s of raw video into memory required about 300 GB of RAM, so the raw video was processed in chunks.

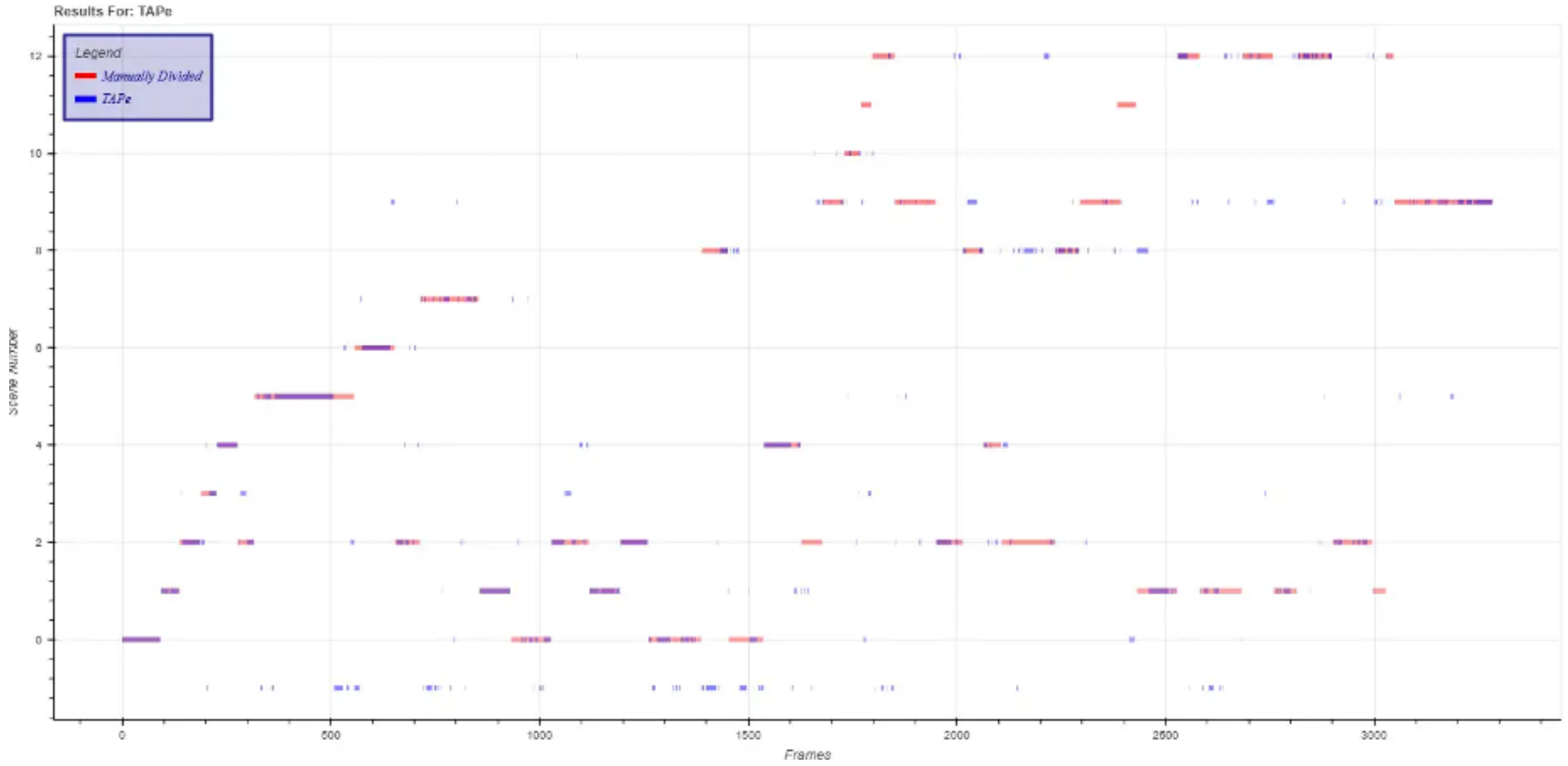

Frame index on the horizontal axis, one colour per HDBSCAN cluster (scene), grey for noise. TAPe gives the most accurate scene boundaries with little noise.

**Figure 1.** Scene segmentation of the fragment with TAPe.

## 4.2. Classical Encodings

Table 1. Classical encodings: index time, clustering time, index size and feature dimensionality.

| Method | Index time, s | Clustering time, s | Index size | Features | Bytes/ feature |
| --- | --- | --- | --- | --- | --- |
| Histogram 8 | 27.32 | 13.35 | 6.5 MB | 512 | 4 |
| Histogram 16 | 26.64 | 111.72 | 52 MB | 4,096 | 4 |
| Histogram 32 | 26.82 | 1,003.64 | 411 MB | 32,768 | 4 |
| Histogram 64 | 28.72 | 9,458.78 | 3.3 GB | 262,144 | 4 |
| Sobel | 18.23 | 4,277.93 | 3.2 GB | 129,600 | 8 |
| Canny | 14.13 | 4,227.2 | 407 MB | 129,600 | 1 |
| Optical flow | 2,958.72 | 8,739 | 3.2 GB | 259,200 | 4 |
| HOG | 530.43 | 2,225.93 | 1.7 GB | 67,968 | 8 |
| VGG16 features (pretrained CNN) | 507.90 | 774.99 | 315 MB | 25,088 | 4 |
| Structural similarity | 1,181.05 | >10,000 | 51 GB | 2,073,600 | 8 |
| FFT | 77.65 | >10,000 | 9.6 GB | 388,800 | 8 |
| TAPe (1 core) | 10-11 | ~1.25 | <1 MB | not disclosed | - |

Table 1 lists the index time, clustering time, index size and feature dimensionality for each classical encoding and for TAPe. Histograms were the closest classical competitor in speed and size, but not in quality. With 16 bins and NTSC luminance, the number of scenes is close to that of TAPe, but scenes dominated by one colour were merged (a white spacecraft was clustered with astronauts in white suits), and about half of the frames were discarded as noise. Channel-averaged histograms were less stable than NTSC-weighted ones. With 128 bins, NTSC histograms produced markedly fewer scenes, and averaged histograms yielded a single scene, with everything else labelled as noise. Sobel features led HDBSCAN to "get lost" in the dimensions. HOG was unstable on objects with ambiguous shape, such as spacesuits seen from different angles.

## 4.3. Pretrained Models

Pretrained models gave similar results to each other and differed mainly in detail. Their clustering time was 34-47 s (excluding DINOv2), indexing 130-1,530 s, and index size 7.6-27 MB (Appendix A).

## 4.4. DINOv2

DINOv2 ViT-B/14 (256 patches of 14x14 pixels for a 224x224 input, 768-dimensional output) was run with the CLS token as the frame descriptor. Indexing took 1 h 27 min on 16 cores (5,220 s; about 83,500 core-seconds), clustering 21.49 s, the index 10.1 MB (768 values of 32 bits per frame). It is the fastest to cluster among pretrained models and separates scenes with rich detail well. Scenes 10-12, which contain the fewest details, are noisy: HDBSCAN found no structure in them. The CLS token summarizes the global semantic content of an image, which may explain why near-empty frames are poorly described. Scene 4 was partly assigned to scene 2 based on face angle and spacesuits rather than faces, suggesting that the similarity learned by the model is driven by pose and clothing (Figure 2).

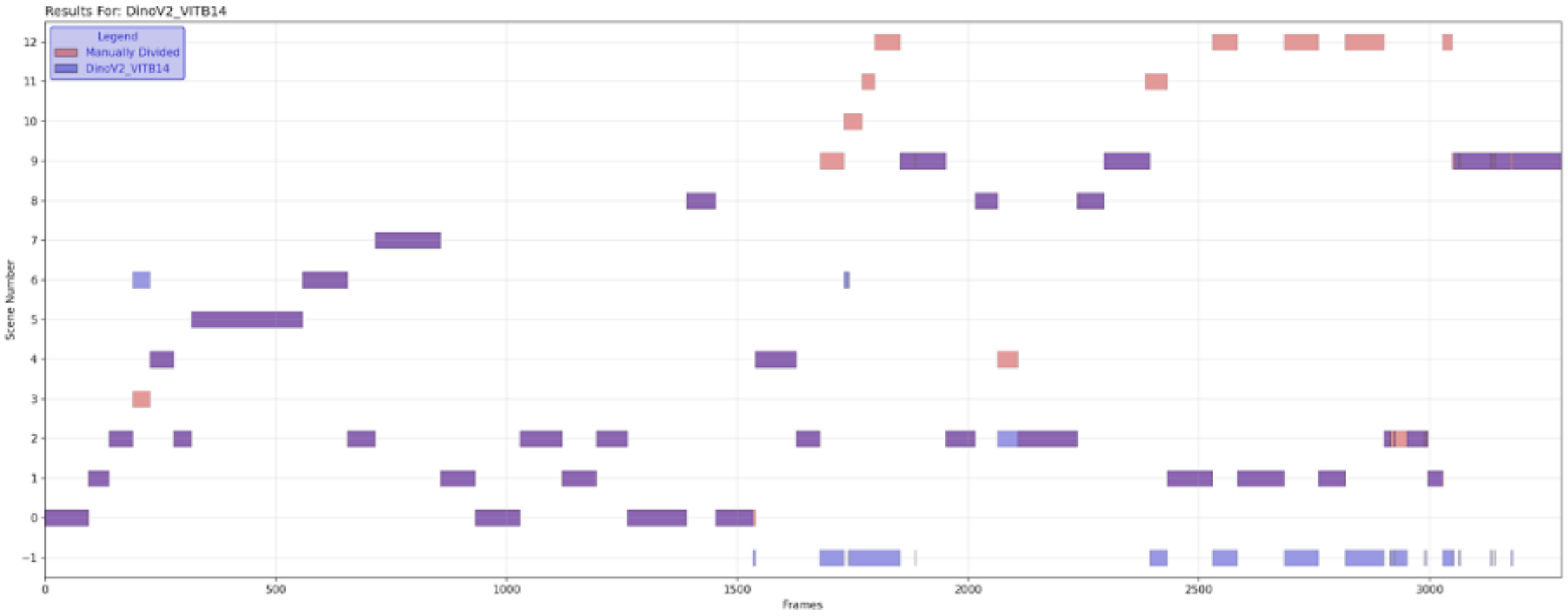

Scenes 10-12 (the least detailed) are noisy: HDBSCAN finds no regularities in them. Part of scene 4 is assigned to scene 2 because of similar face angles and spacesuits.

**Figure 2.** Scene segmentation with DINOv2 ViT-B/14.

## 4.5. Summary

Table 2 summarises the comparison of TAPe with DINOv2 ViT-B/14 and with the best classical encoding.

Table 2. TAPe versus DINOv2 ViT-B/14 and the best classical encoding.

| Property | TAPe | DINOv2 ViT-B/14 | Best classical | Ratio TAPe vs DINOv2 |
| --- | --- | --- | --- | --- |
| Index time | 10-11 s (1 core) | 5,220 s (16 cores) | 14-29 s (Canny, Sobel, histograms) | ~475x wall-clock; ~7,600x core-seconds |
| Clustering time | ~1.25 s | 21.5 s | 13.4 s (Hist-8, poor quality) | ~17x |
| Index size | <1 MB | 10.1 MB | 6.5 MB (Hist-8) | > 10x |
| Quality | best, low noise | good, noisy on low-detail scenes | unstable | - |

## 5. Discussion

Why the encoding matters. Clustering time is nearly constant across pretrained models (34-47 s, excluding DINOv2) and grows with dimensionality and redundancy for classical encodings (for example, 13 s to 9,459 s for histograms from 512 to 262,144 features). TAPe reaches the lowest clustering time with the smallest index, which is consistent with TAPe values being structured so that frames of one scene lie close together.

Failure modes of pretrained models. Models trained on larger volumes of data more often handled "empty" frames correctly, treating them as frames that still carry meaning; whether such frames were grouped with dark frames depended on how recent the model was. The pretrained networks lost detail between neighbouring, very similar frames, and had difficulty with strong motion blur and with frames lacking distinctive details or colour. We attribute this to training for a specific task and to the nature of their training data. Smaller models gave more detailed but noisier partitions; the exception was ShuffleNet V2 x0.5: we hypothesise that it was trained on a very small amount of material, which makes it unstable and leads it to redistribute frames across scenes. MobileNetV3, in particular the Small variant, gave the least noise and the most detail among non-TAPe methods in our visual assessment.

### 5.1. Limitations

- A single video fragment; generalization to other genres, resolutions and frame rates is untested.

- Unequal compute: TAPe ran on a single CPU core (with SIMD), while the other methods used multiple cores (16 cores of an Intel Xeon E5-2697). Implementations differ (PyTorch for neural networks), so complete pipelines are compared, not individual algorithms.

- The TAPe parameters and internals are not disclosed here, so the experiment cannot be reproduced by third parties without access to the TAPe implementation.

## 6. Conclusion

Under a fixed HDBSCAN protocol, a TAPe index of under 1 MB built on one CPU core in 10-11 s allowed HDBSCAN to segment a film fragment in about 1.25 s, with the least noise among 40+ encodings. The closest pretrained competitor, DINOv2, required about 475 times more wall-clock time to index and degraded on low-detail scenes. The quality assessment is qualitative and limited to one video; a larger annotated benchmark is the next step.

# Appendix A. Pretrained Models

Table A.1. Pretrained models: index time, clustering time, index size and parameters.

| Model | Variant | Index time, s | Clustering time, s | Index size, MB | Params, M |
| --- | --- | --- | --- | --- | --- |
| ConvNeXt (2022) | Tiny | 235.1 | 46.71 | 10.11 | 28.6 |
| | Small | 373.76 | 46.35 | 10.11 | 50.2 |
| | Base | 540.88 | 45.59 | 13.48 | 88.6 |
| | Large | 962.17 | 45.16 | 20.21 | 197.8 |
| EfficientNet V2 (2021) | S | 562.3 | 43.07 | 16.85 | 21.5 |
| | M | 839.03 | 42.97 | 16.85 | 54.1 |
| | L | 1259.9 | 43.27 | 16.85 | 118.5 |
| RegNet_Y (2020) | 800MF | 244.69 | 43.12 | 10.11 | 6.4 |
| | 1.6GF | 391.08 | 43.09 | 11.69 | 11.2 |
| | 3.2GF | 347.59 | 46.21 | 19.9 | 19.4 |
| Swin (2021) | T | 284.39 | 41.57 | 10.11 | 28.3 |
| | S | 497.48 | 40.88 | 10.11 | 49.6 |
| | B | 694.84 | 44.41 | 13.48 | 87.8 |
| ViT (2020) | B/16 | 537.44 | 44.29 | 10.11 | 86.6 |
| | B/32 | 234.29 | 40.8 | 10.11 | 88.2 |
| | L/16 | 1529.23 | 43.82 | 13.48 | 304.3 |
| Inception (2015) | V3 | 370.82 | 40.82 | 26.95 | 27.2 |
| DenseNet (2016) | 121 | 452.96 | 44.22 | 13.48 | 8 |
| | 169 | 523.12 | 41.22 | 21.9 | 14.1 |
| | 201 | 625.96 | 44.83 | 25.27 | 20 |
| ResNeXt (2016) | 50_32x4d | 314.22 | 39.37 | 26.95 | 25 |
| | 101_32x8d | 750.81 | 39.24 | 26.95 | 88.8 |
| Wide ResNet (2016) | 50_2 | 501.32 | 39.28 | 26.95 | 68.9 |
| | 101_2 | 856.3 | 39.21 | 26.95 | 126.9 |
| MobileNetV3 | Small | 169.98 | 39.03 | 7.58 | 2.5 |
| | Large | 184.09 | 37.67 | 12.63 | 5.5 |
| ShuffleNet V2 (2018) | x0.5 | 129.51 | 38.06 | 13.48 | 1.4 |
| | x1.5 | 164 | 41.37 | 13.48 | 3.5 |
| MNASNet (2018) | 0.5 | 144.73 | 41.39 | 16.85 | 2.2 |
| | 0.75 | 165.67 | 36.17 | 16.85 | 3.2 |
| | 1.0 | 152.96 | 36.68 | 16.85 | 4.4 |
| | 1.3 | 188.71 | 33.96 | 16.85 | 6.3 |
| DINOv2 (2023) | ViT-B/14 | 5220 | 21.49 | 10.1 | 86 |

## Appendix B. Per-Method Clustering Plots

Each figure shows the scene segmentation of the fragment for one method under the same HDBSCAN parameters as for TAPe. In every plot the horizontal axis is the frame index, colours denote HDBSCAN clusters and grey denotes noise. Quality was assessed visually (empirically); no quantitative metric was applied. Figures B.1–B.9 show the classical methods and VGG16; B.10-B.37 show the pretrained models in the order of Table A.1 (variants for which no plot was produced are listed in the table only).

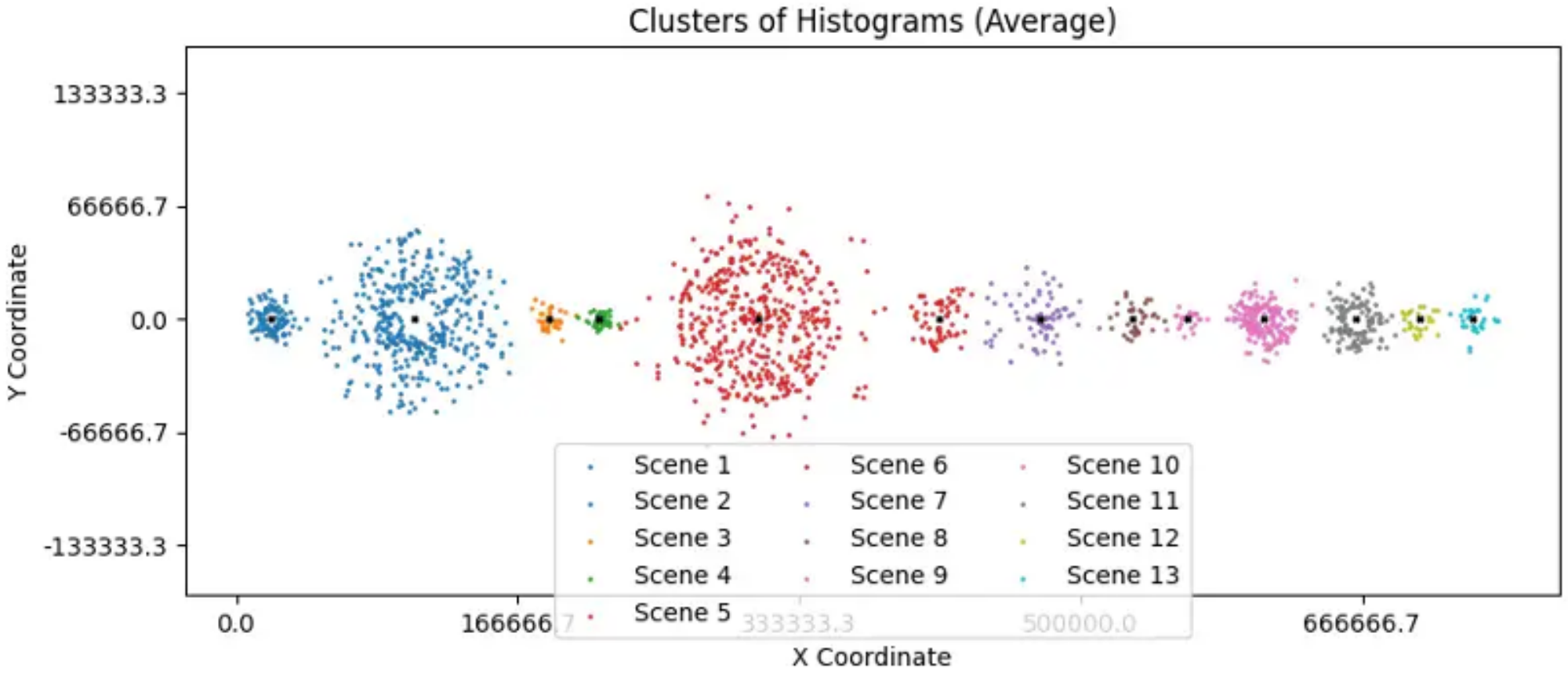

Firm division into scenes with a scene count close to TAPe, but scenes with many same-coloured pixels are merged (a white spacecraft with astronauts in white suits); about half of the frames are discarded as noise.

**Figure B.1.** Histogram, 16 bins, NTSC.

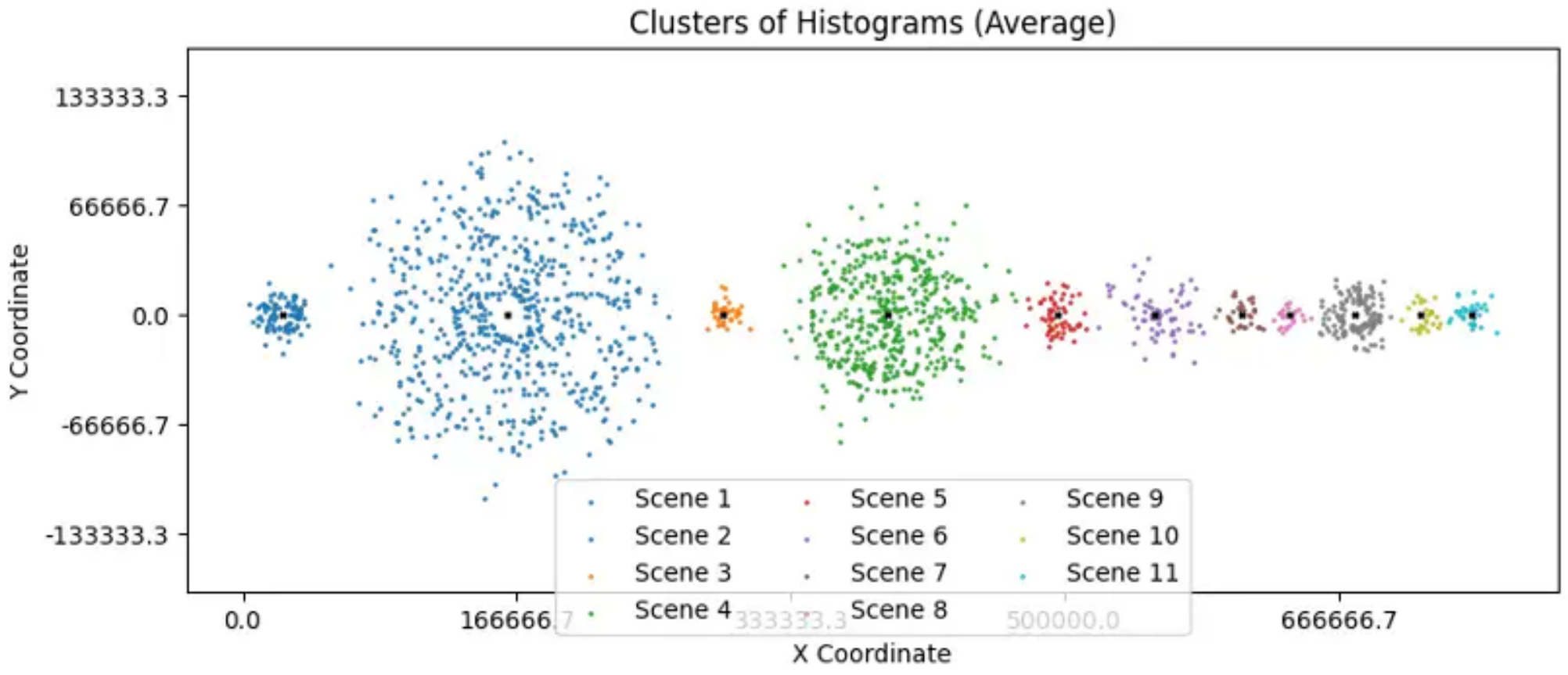

Unstable: more noise (unassigned frames) and frames that should not be similar are equalised.

**Figure B.2.** Histogram, 16 bins, channel average.

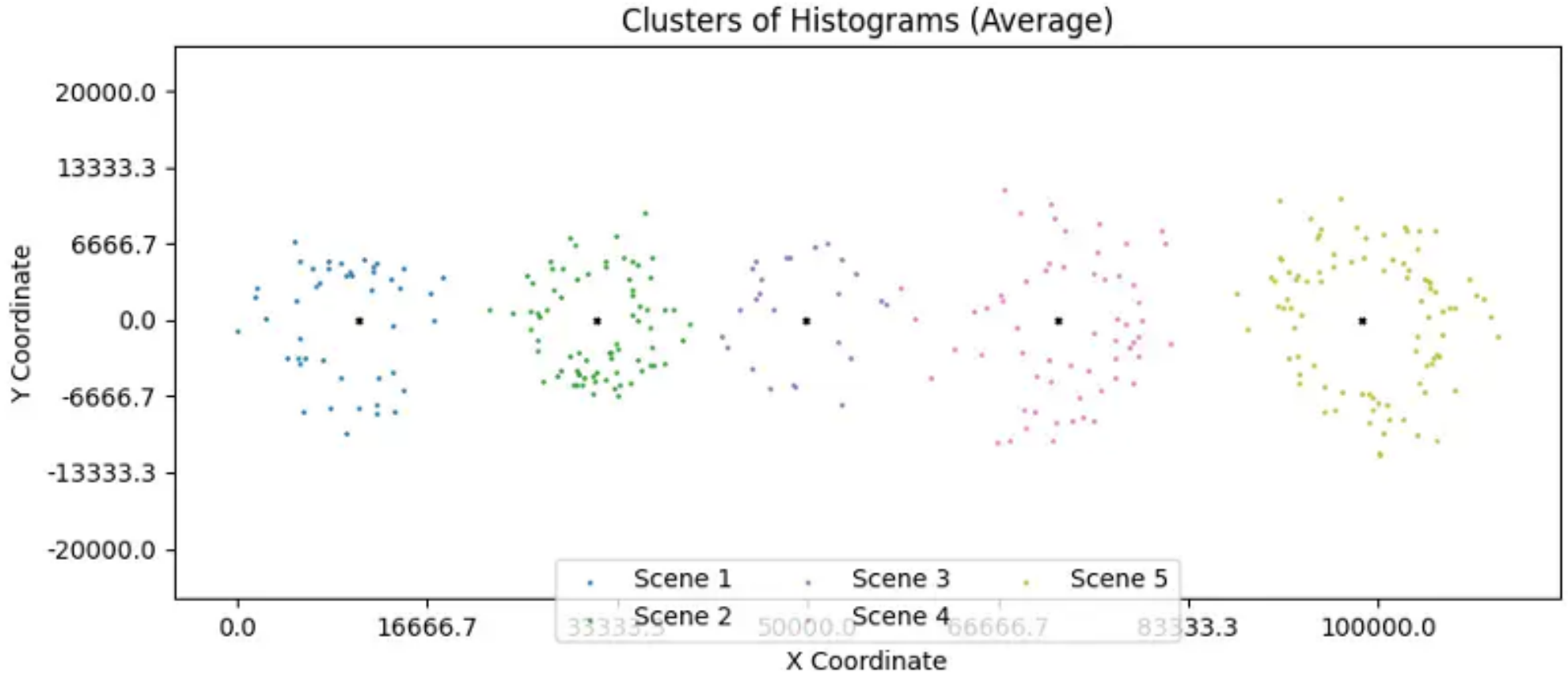

The number of scenes drops considerably compared with 16 bins.

**Figure B.3.** Histogram, 128 bins, NTSC.

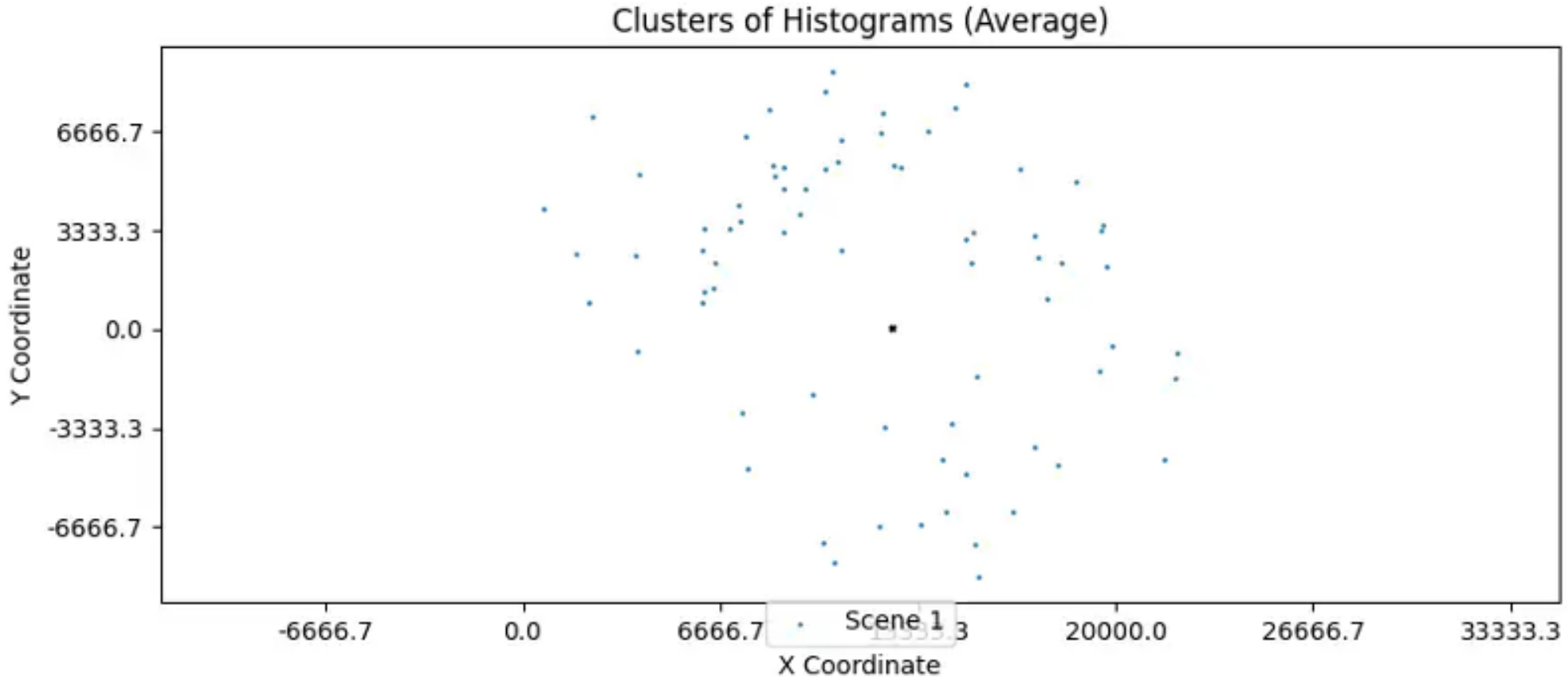

HDBSCAN is confused by the data and finds a single scene (where the screen has many white pixels); everything else is noise.

**Figure B.4.** Histogram, 128 bins, channel average.

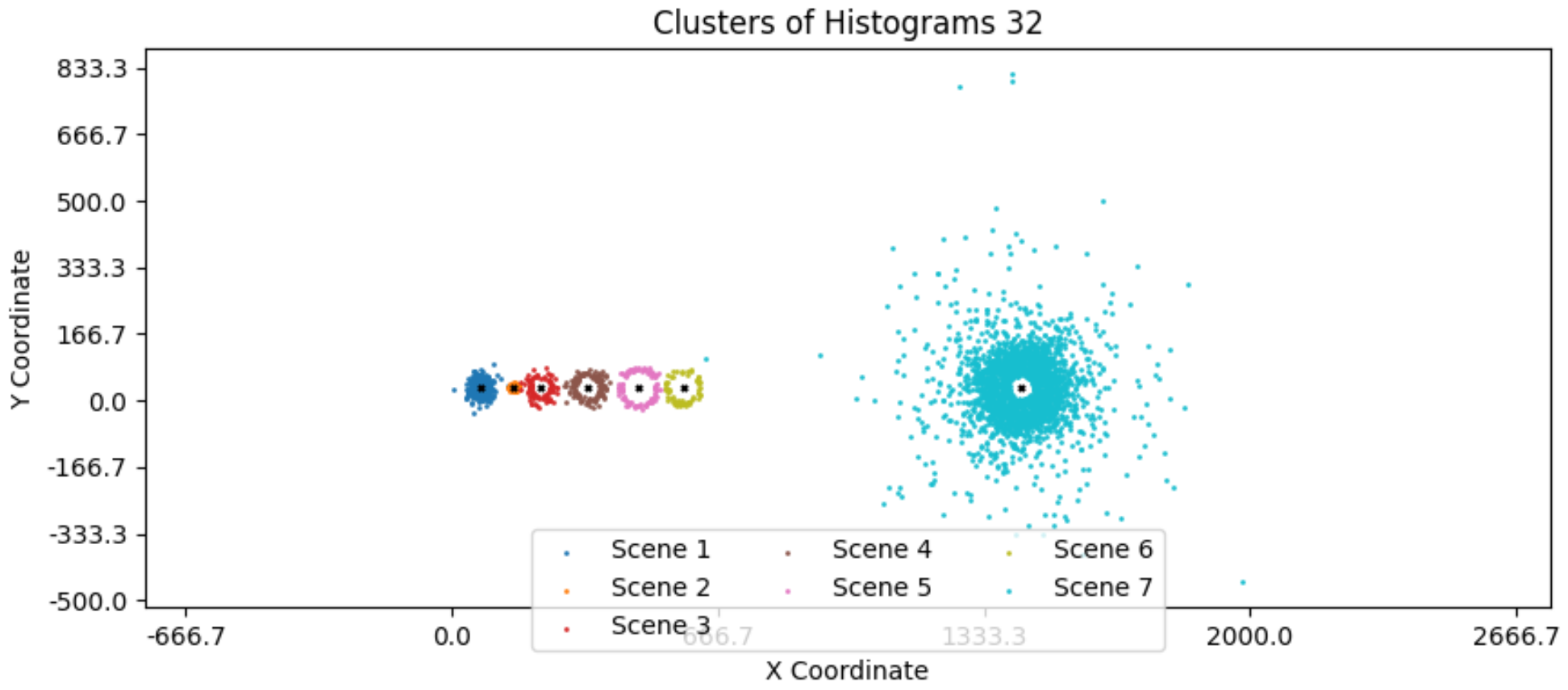

HDBSCAN "gets lost" in the dimensions.

**Figure B.5.** Sobel edge detection.

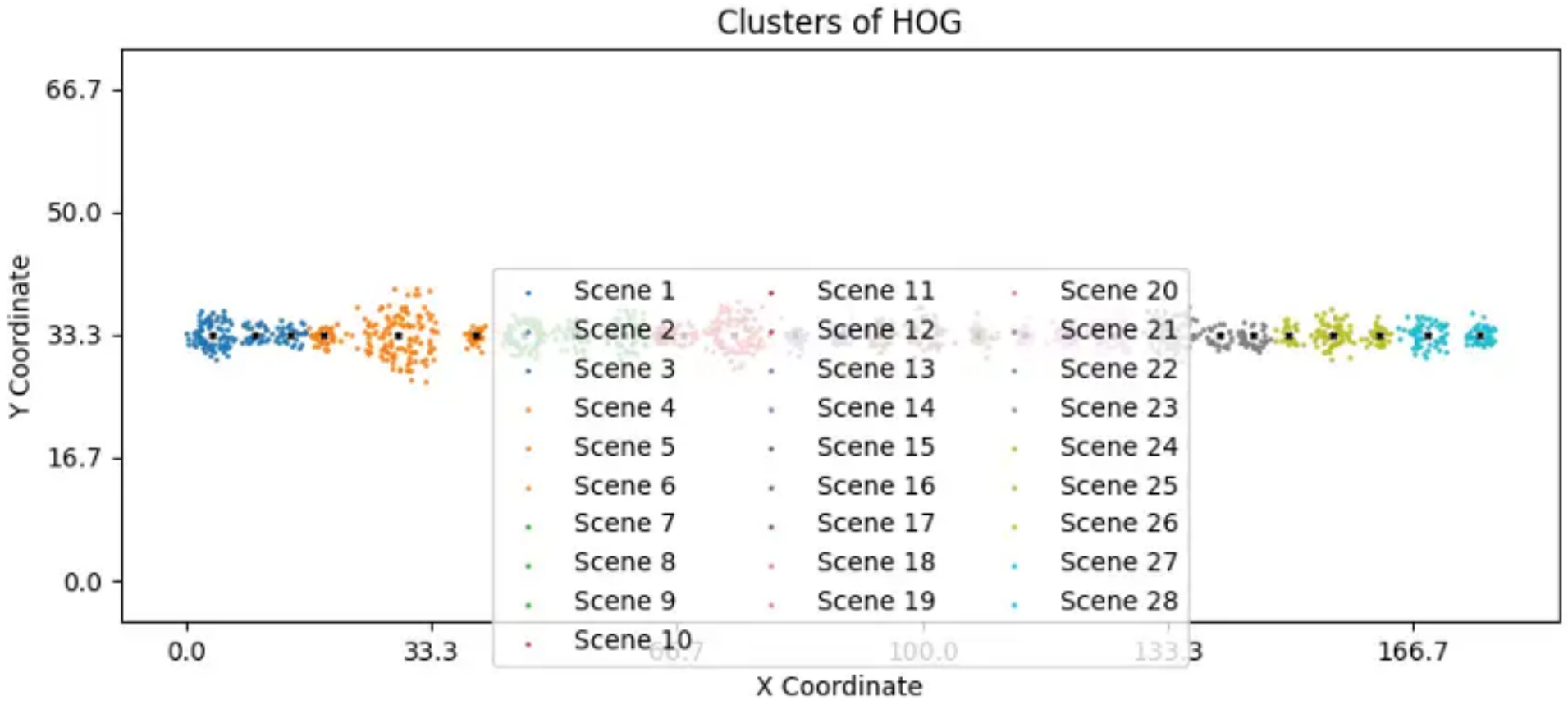

Very unstable: over-splitting into scenes; objects with ambiguous shape, for example spacesuits seen from different angles, are hard to analyse.

**Figure B.6.** Histogram of oriented gradients (HOG).

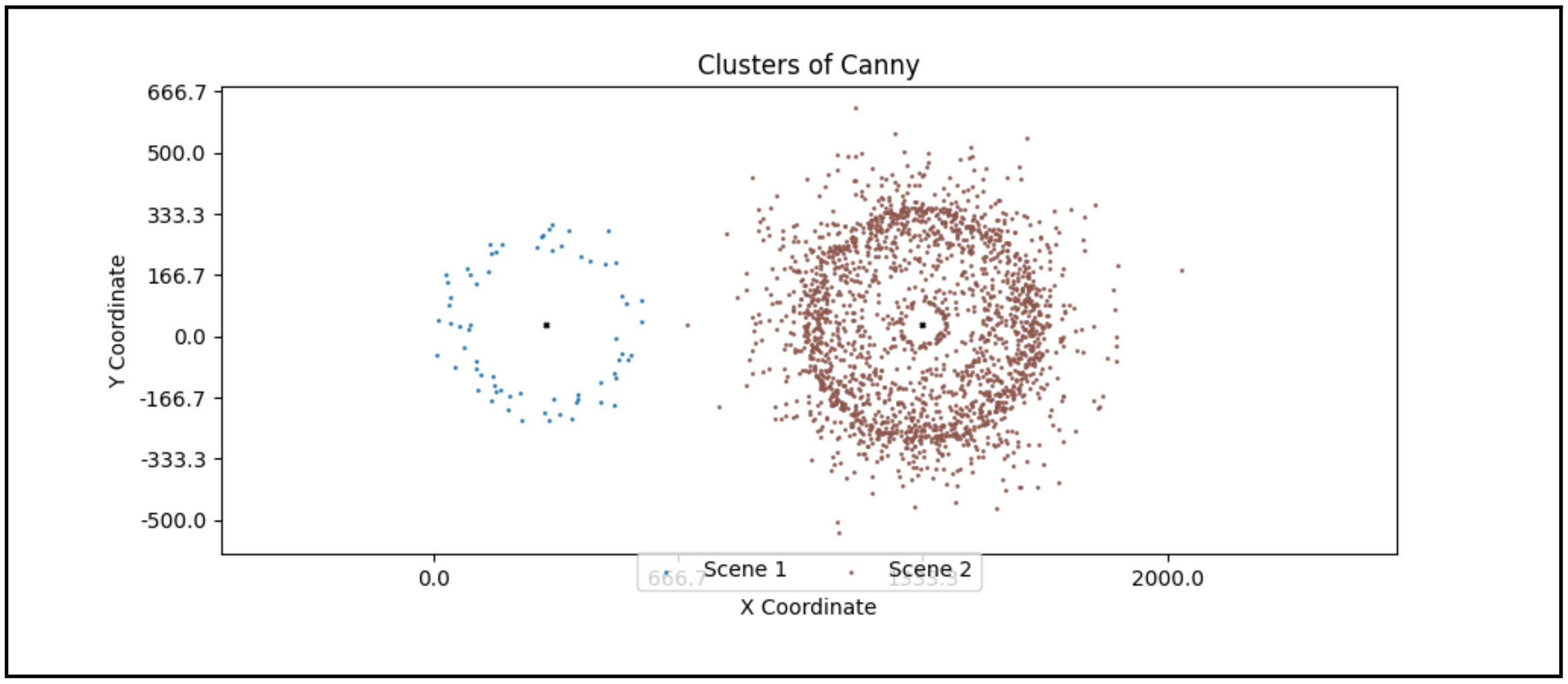

**Figure B.7.** Canny edge detection.

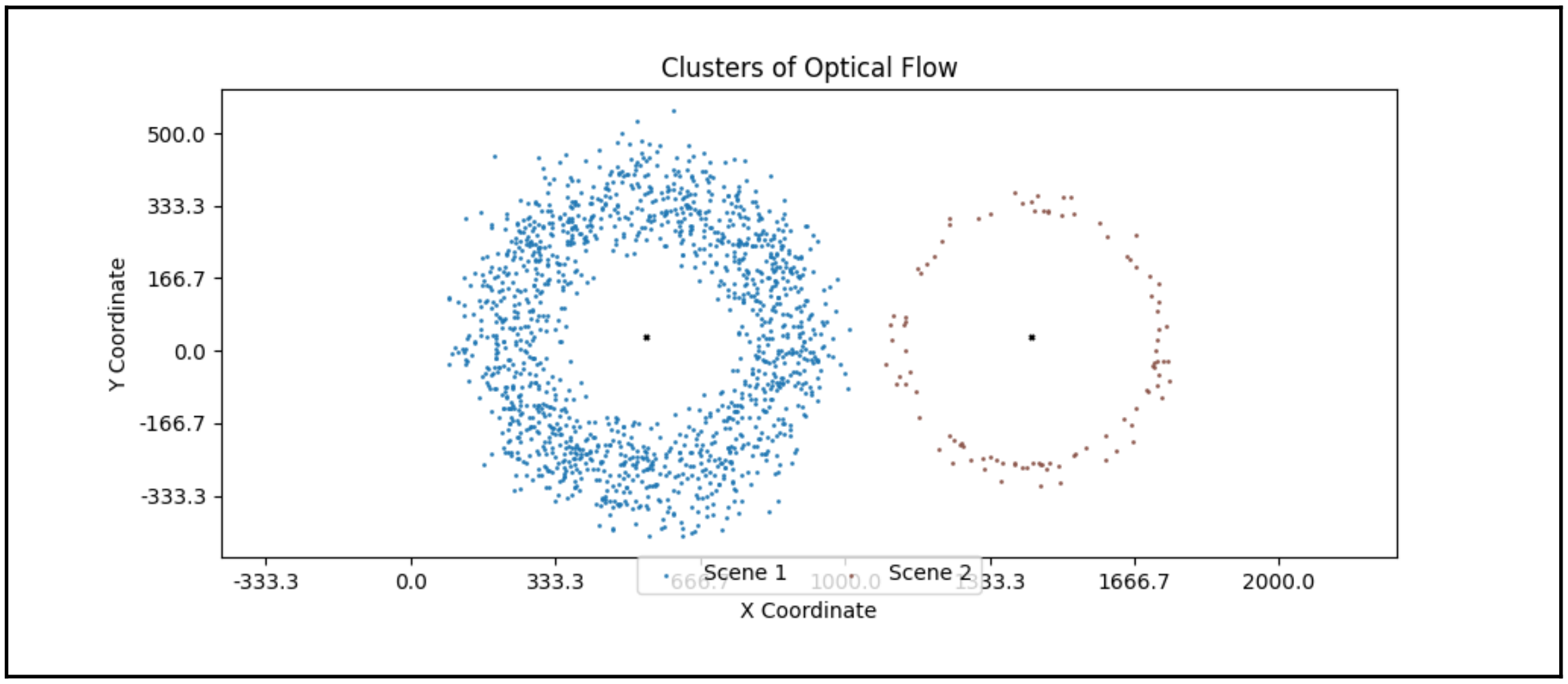

**Figure B.8.** Optical flow.

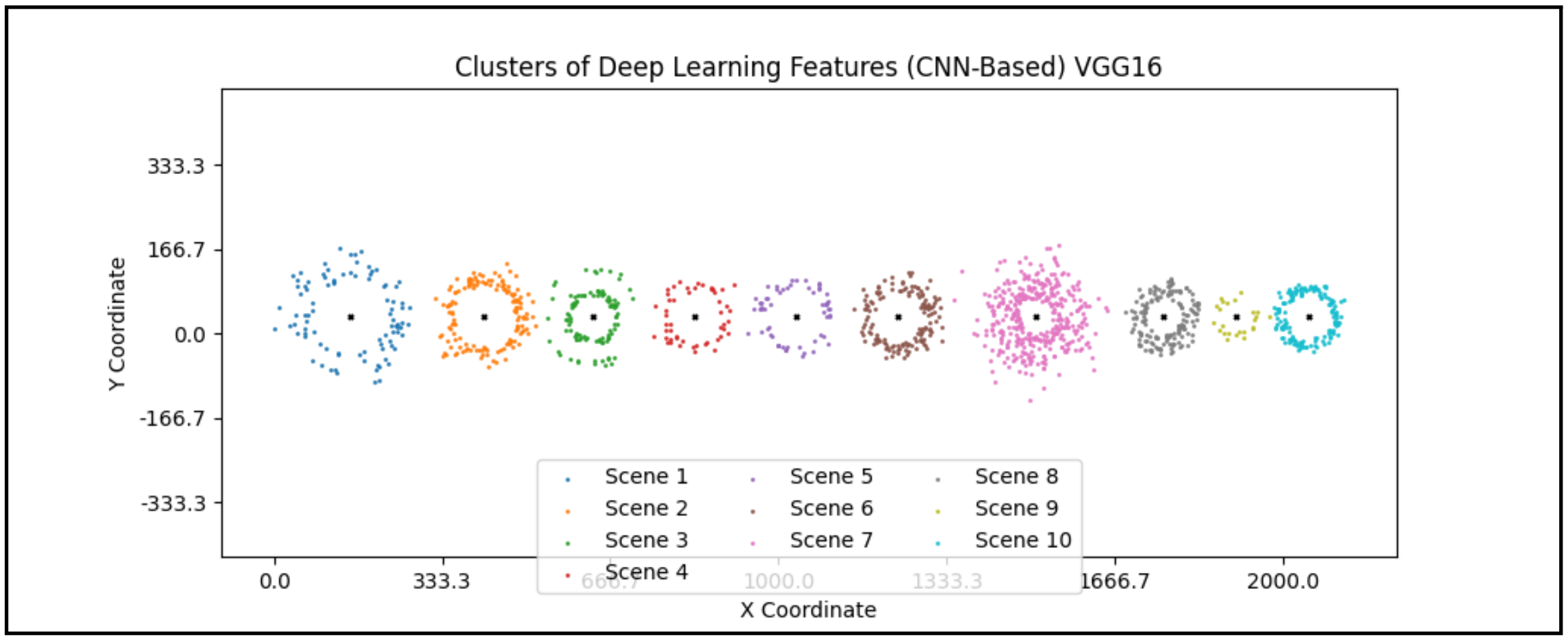

**Figure B.9.** VGG16 features (pretrained CNN).

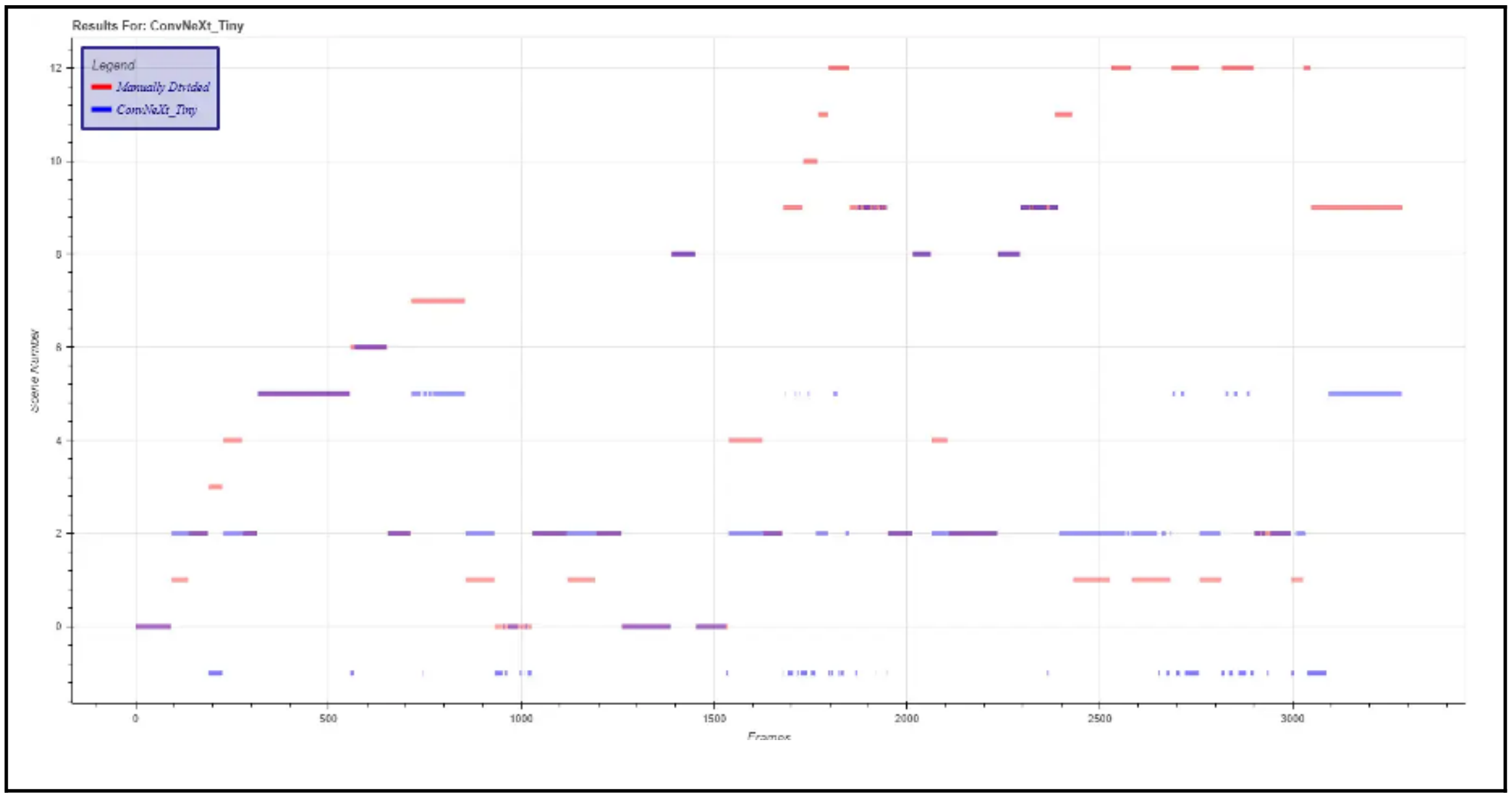

**Figure B.10.** ConvNeXt, variant Tiny.

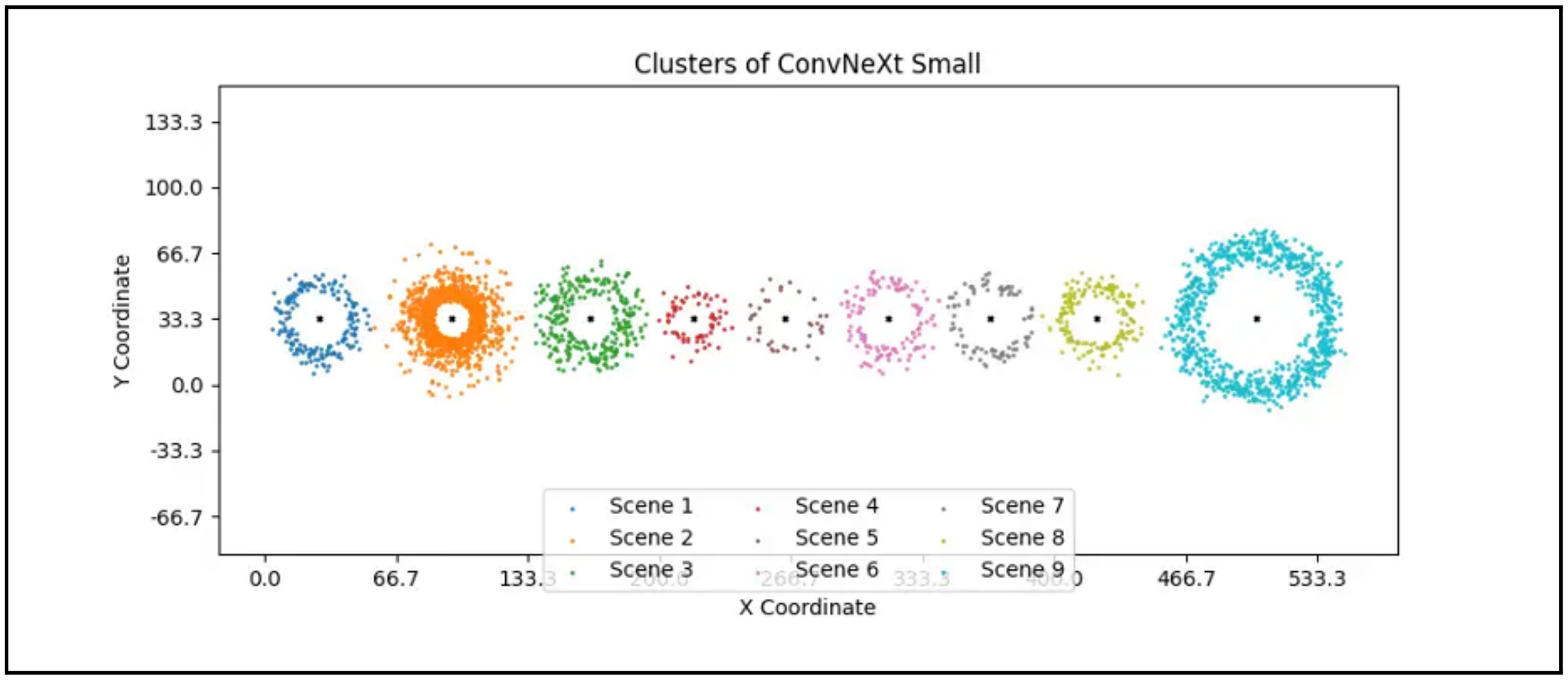

**Figure B.11.** ConvNeXt, variant Small.

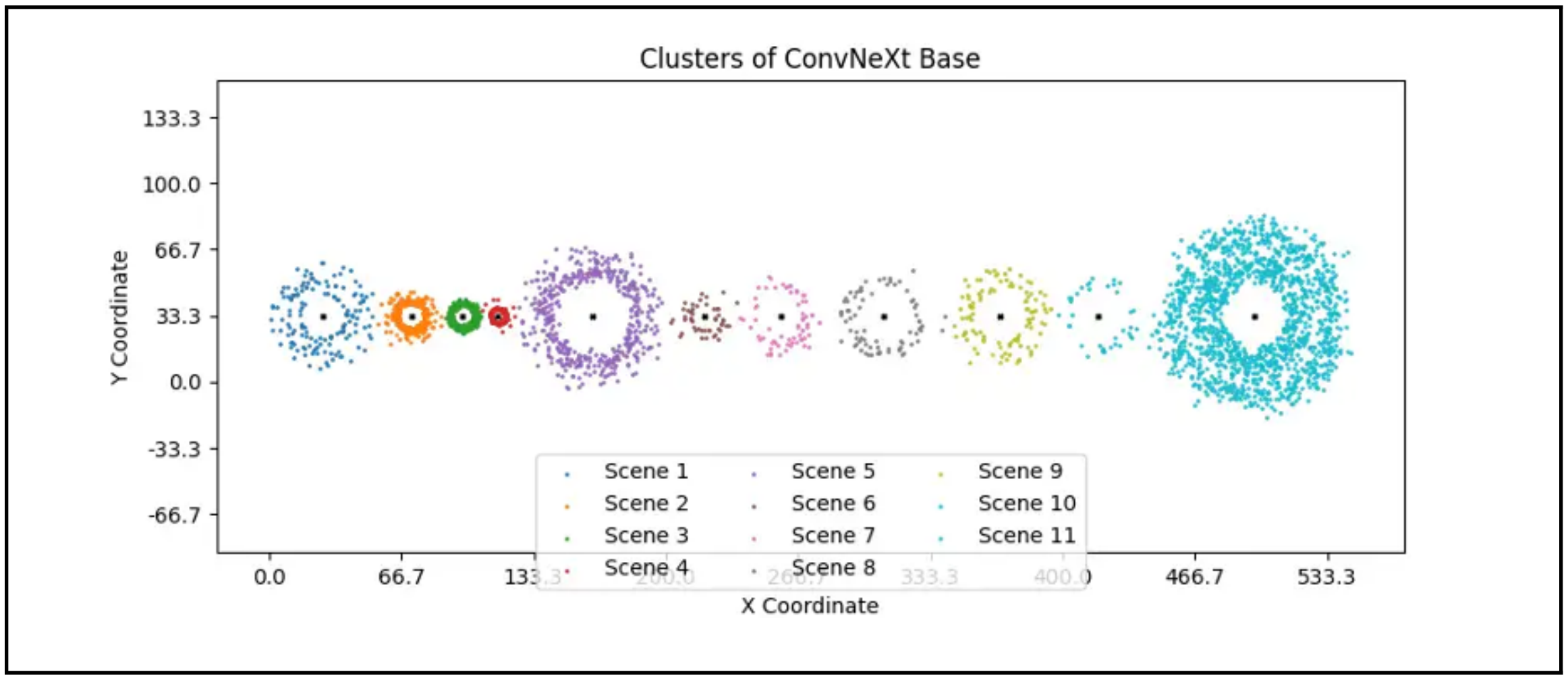

**Figure B.12.** ConvNeXt, variant Base.

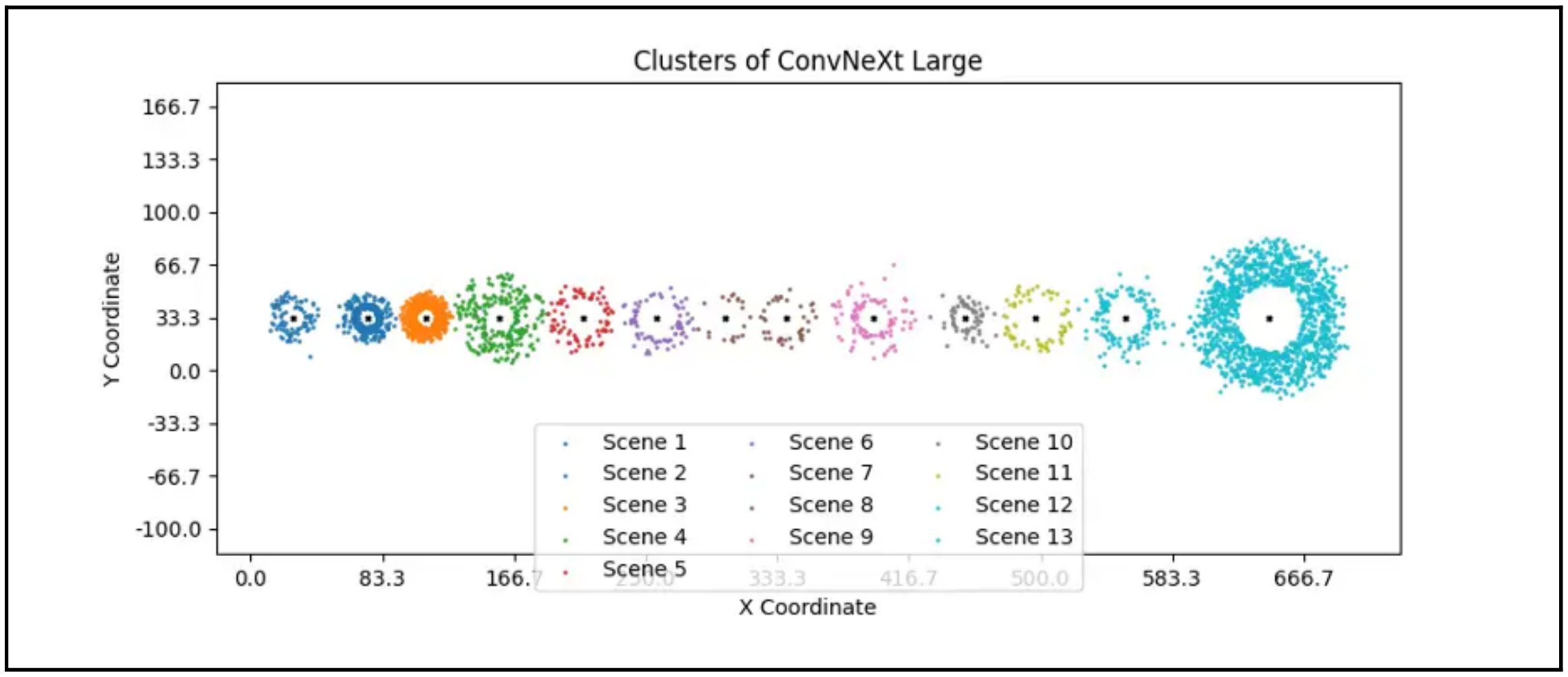

**Figure B.13.** ConvNeXt, variant Large.

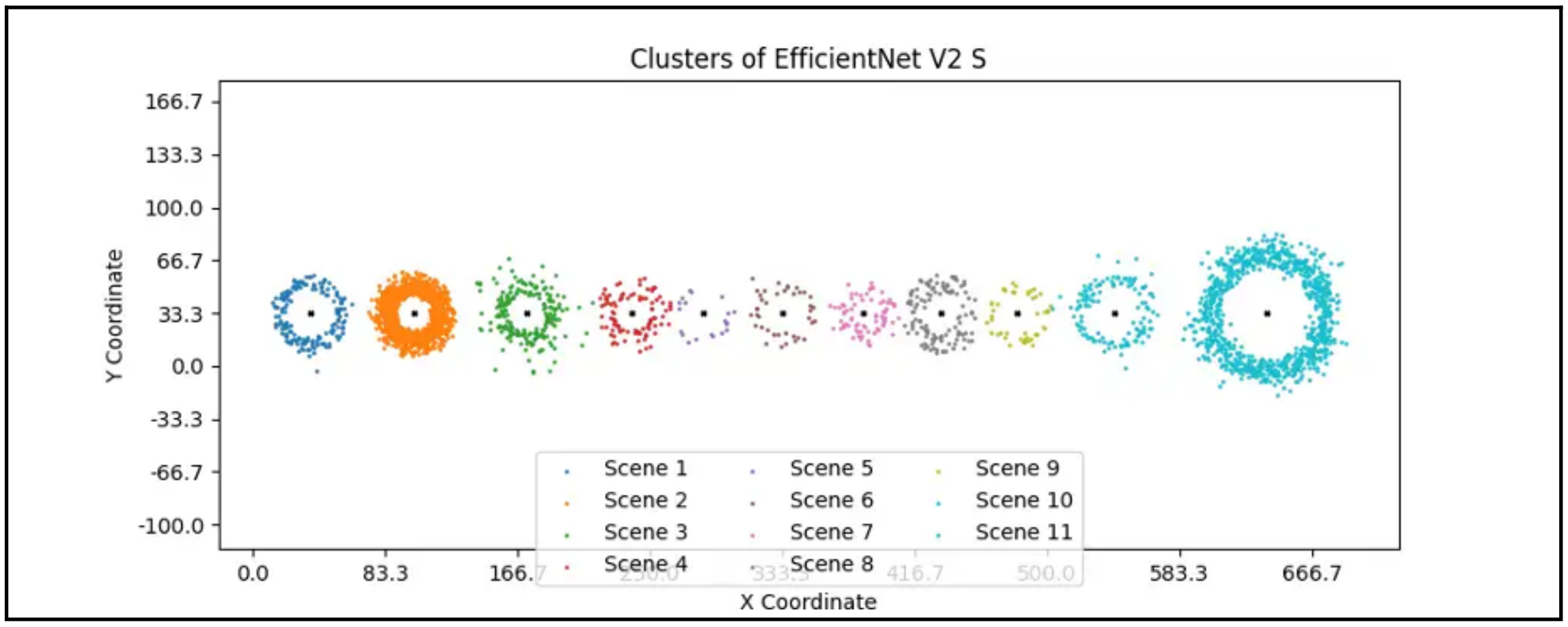

**Figure B.14.** EfficientNetV2, variant S.

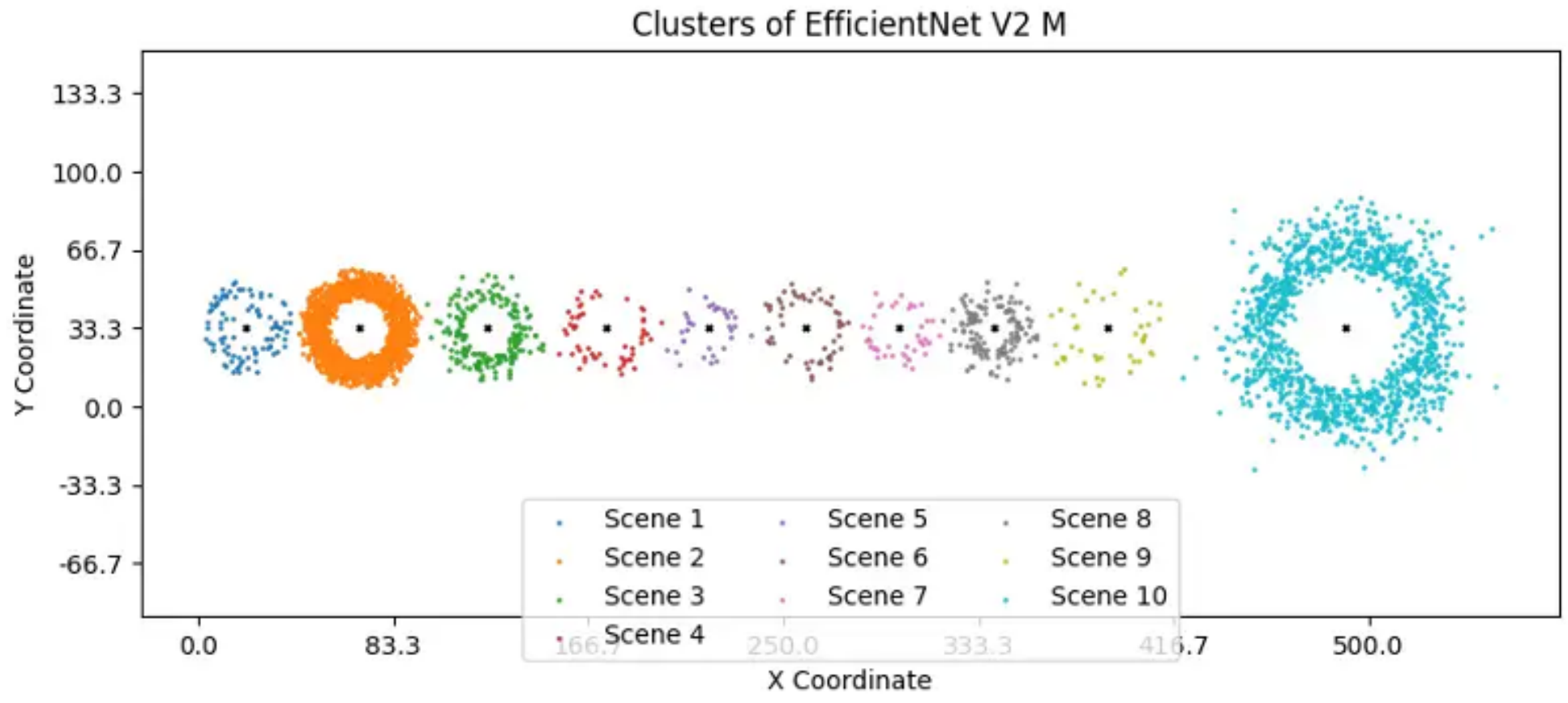

**Figure B.15.** EfficientNetV2, variant M.

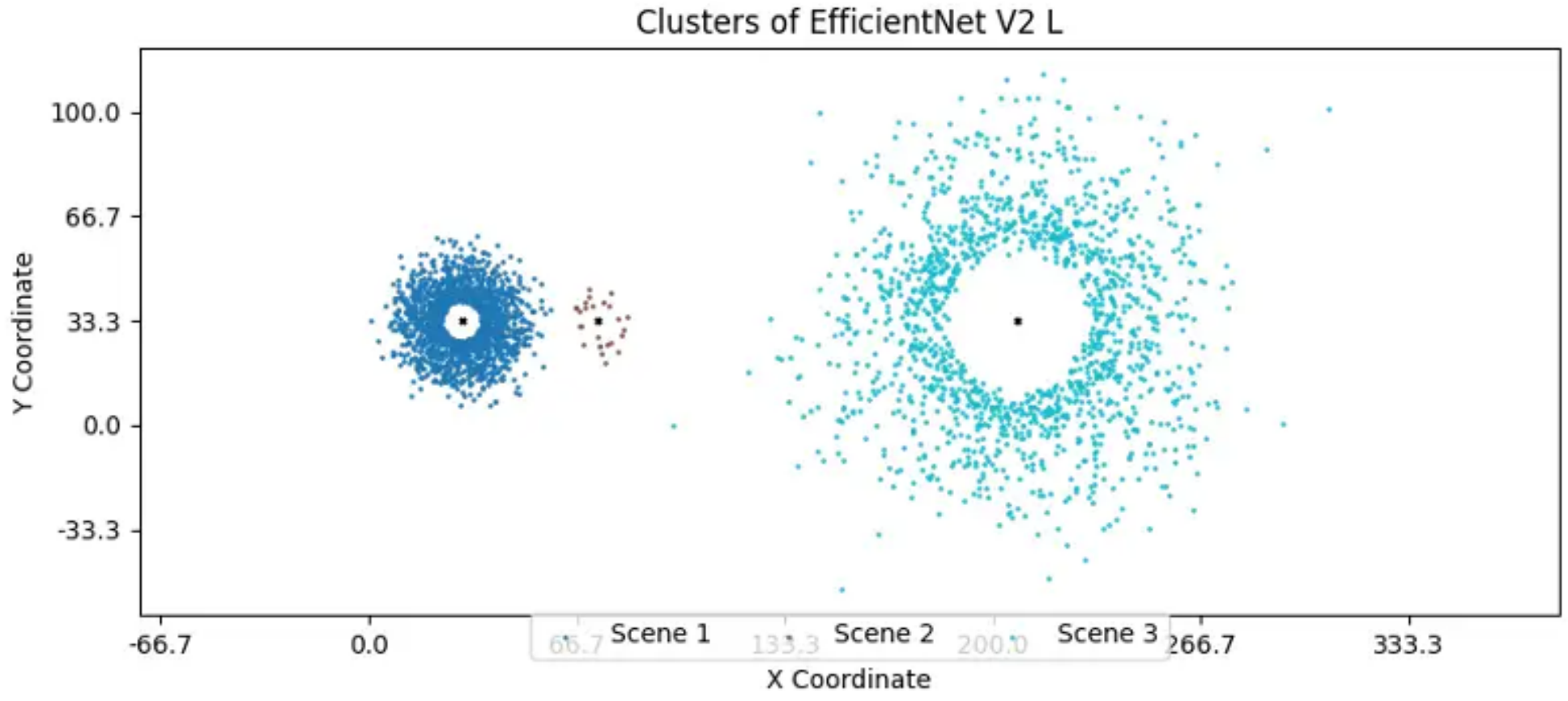

**Figure B.16.** EfficientNetV2, variant L.

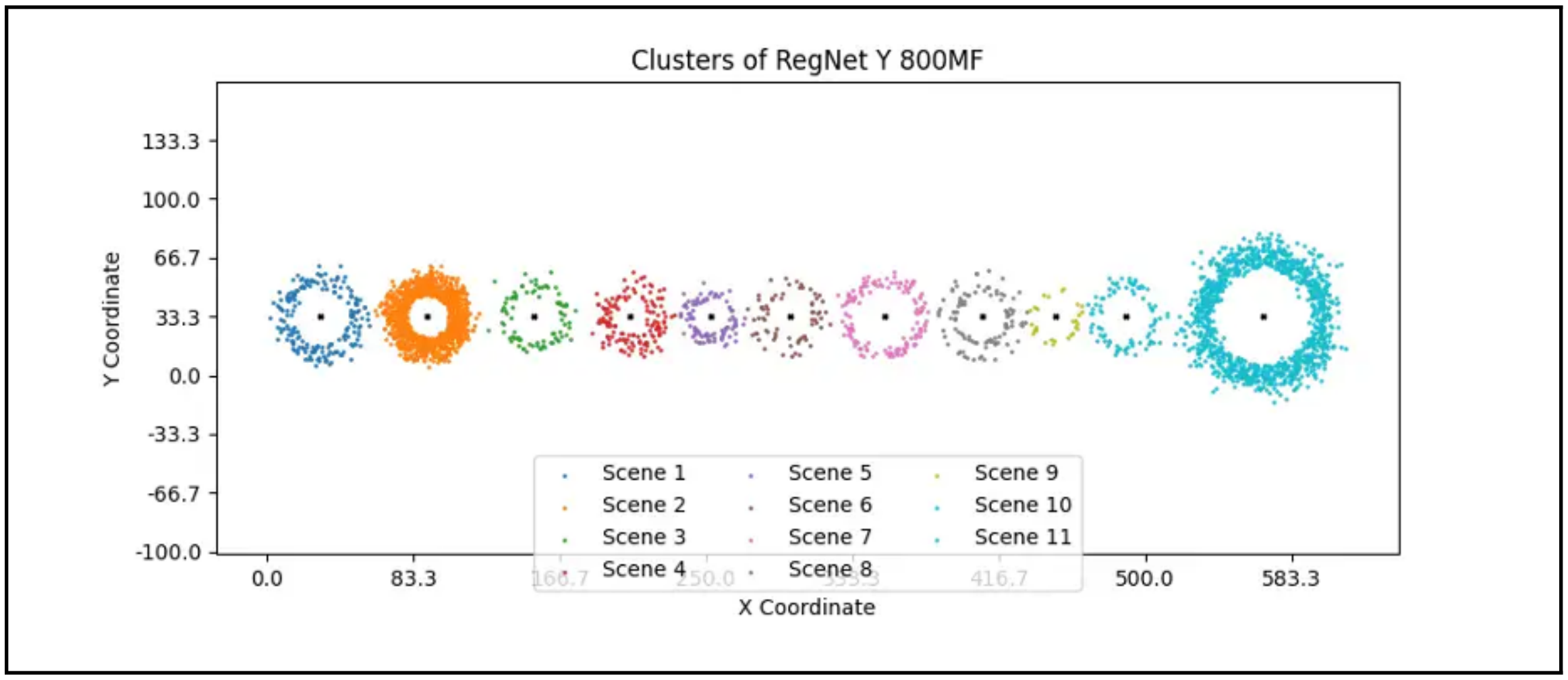

**Figure B.17.** RegNet_Y, variant 800MF.

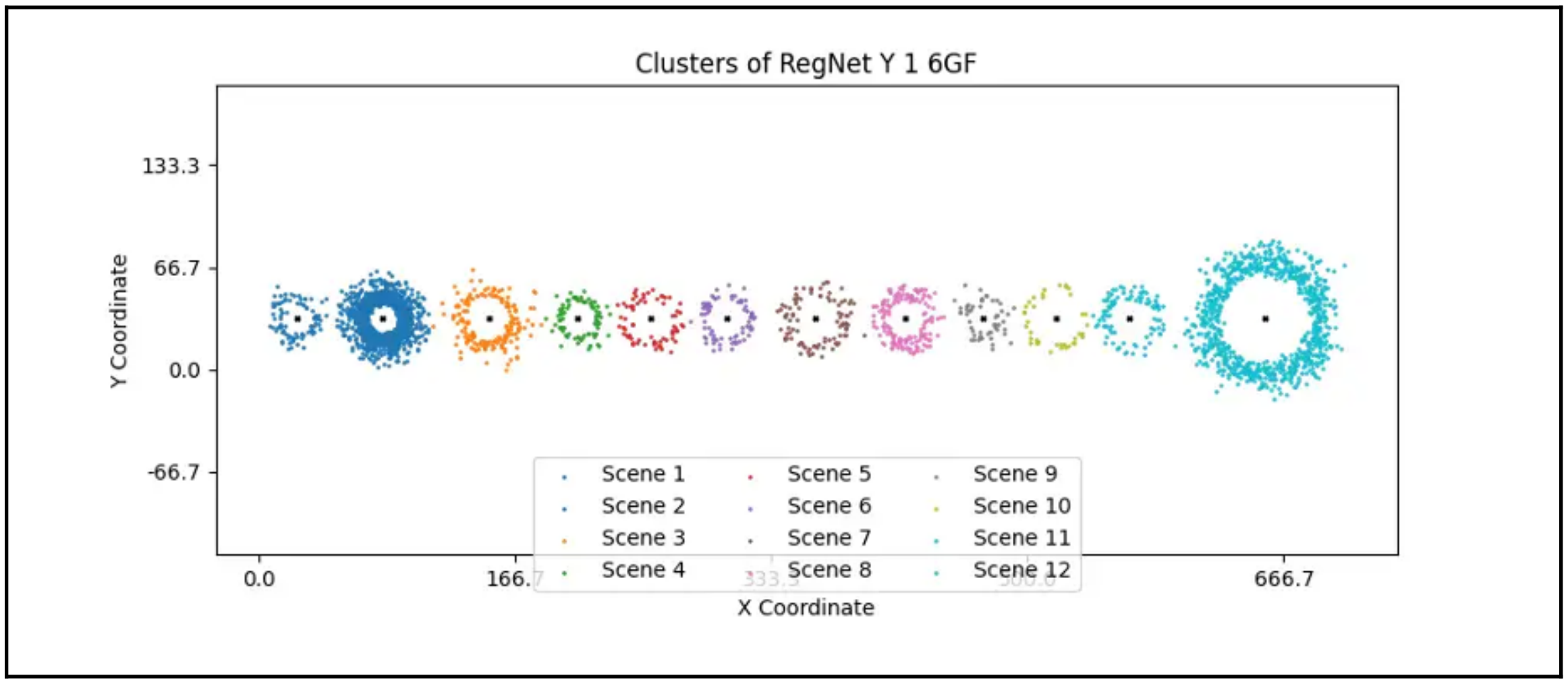

**Figure B.18.** RegNet_Y, variant 1.6GF.

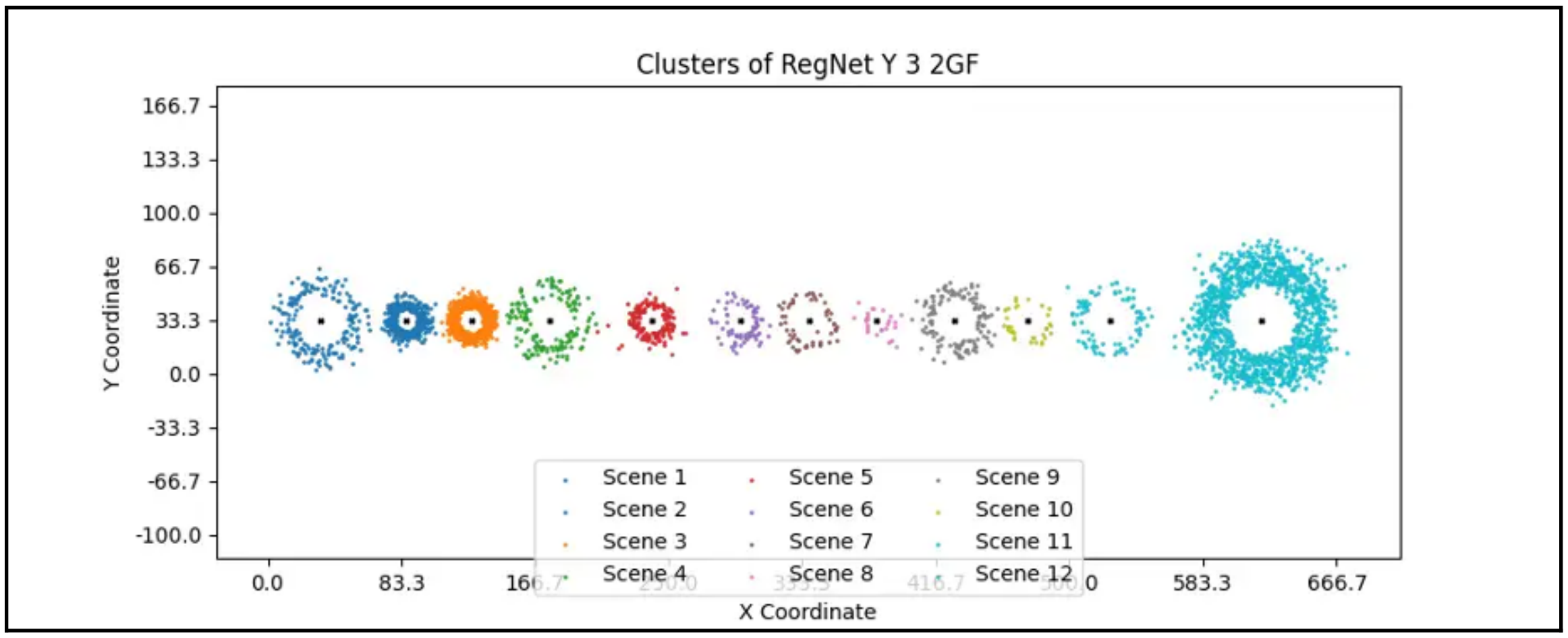

**Figure B.19.** RegNet_Y, variant 3.2GF.

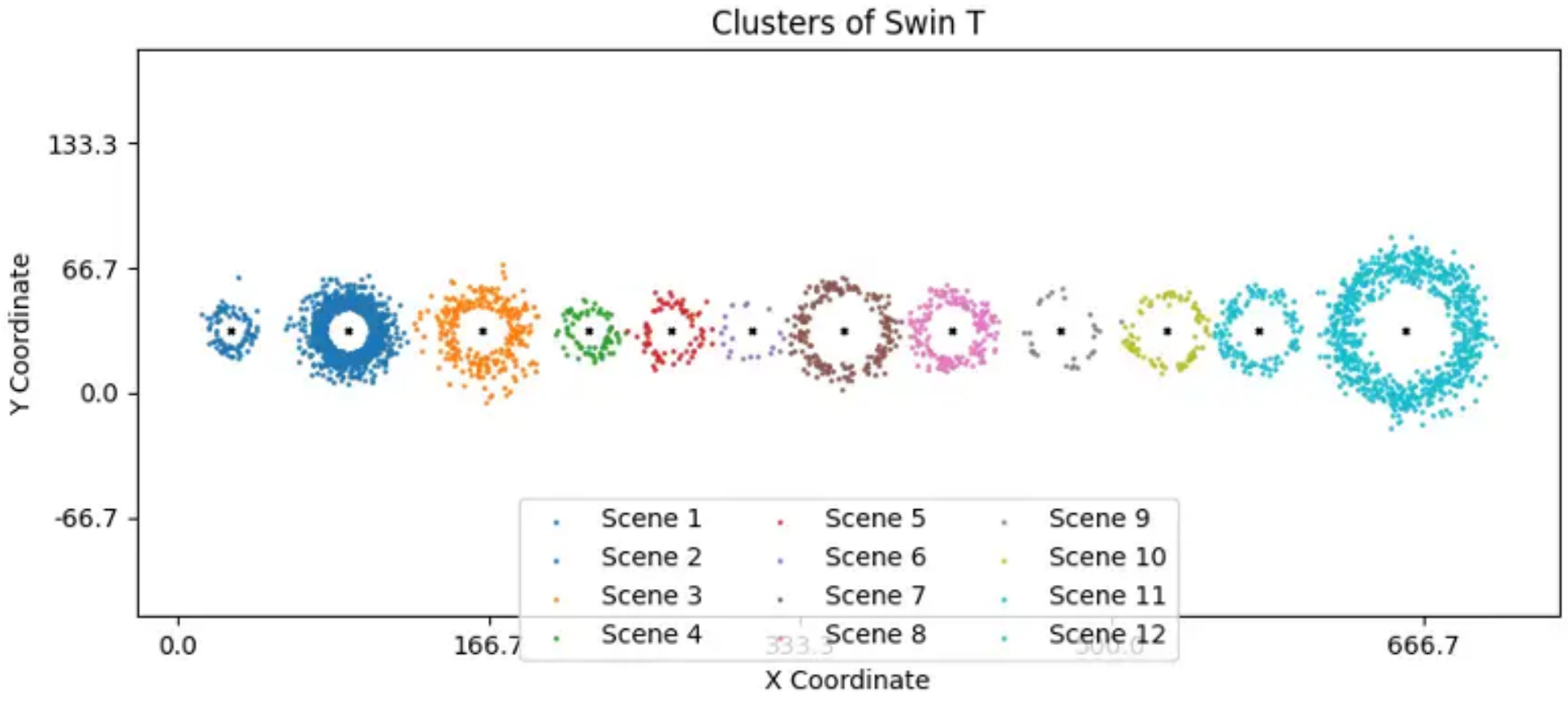

**Figure B.20.** Swin, variant T.

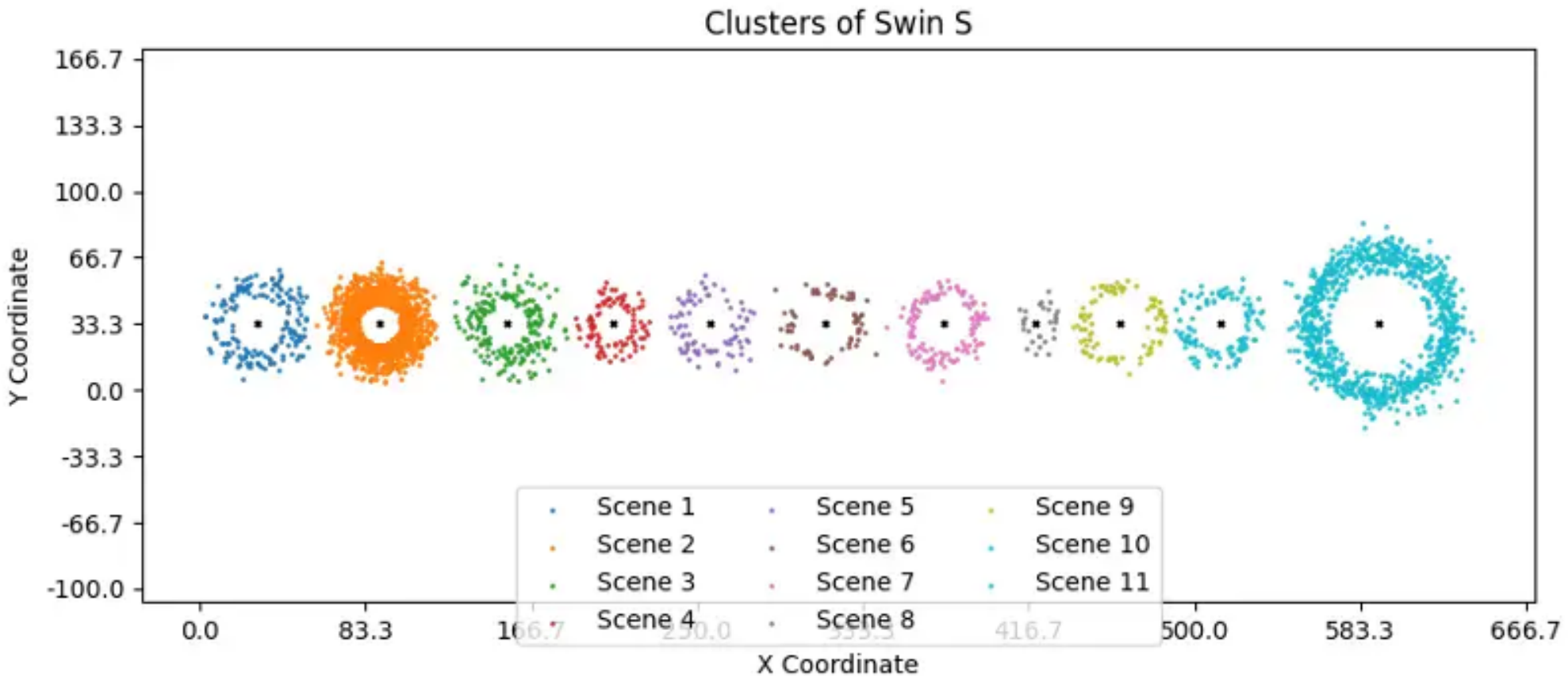

**Figure B.21.** Swin, variant S.

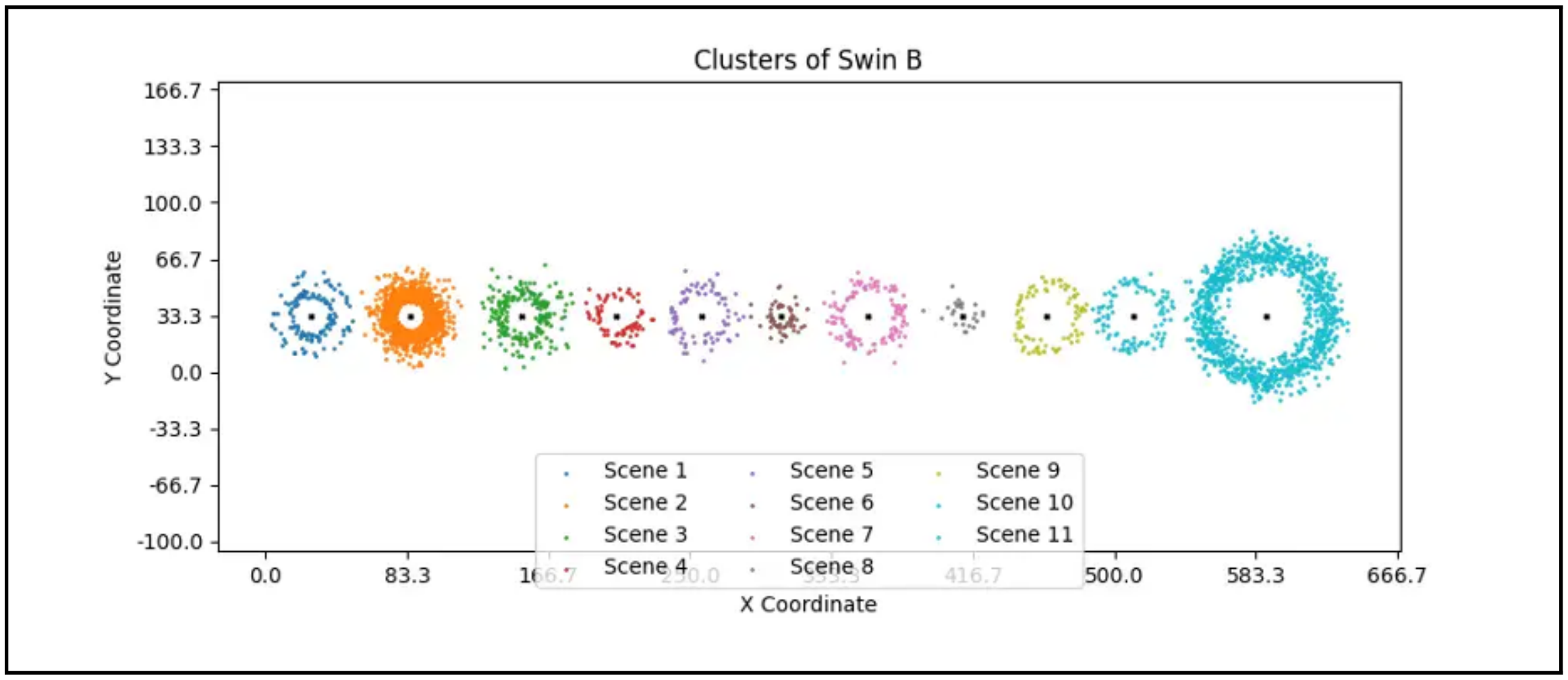

**Figure B.22.** Swin, variant B.

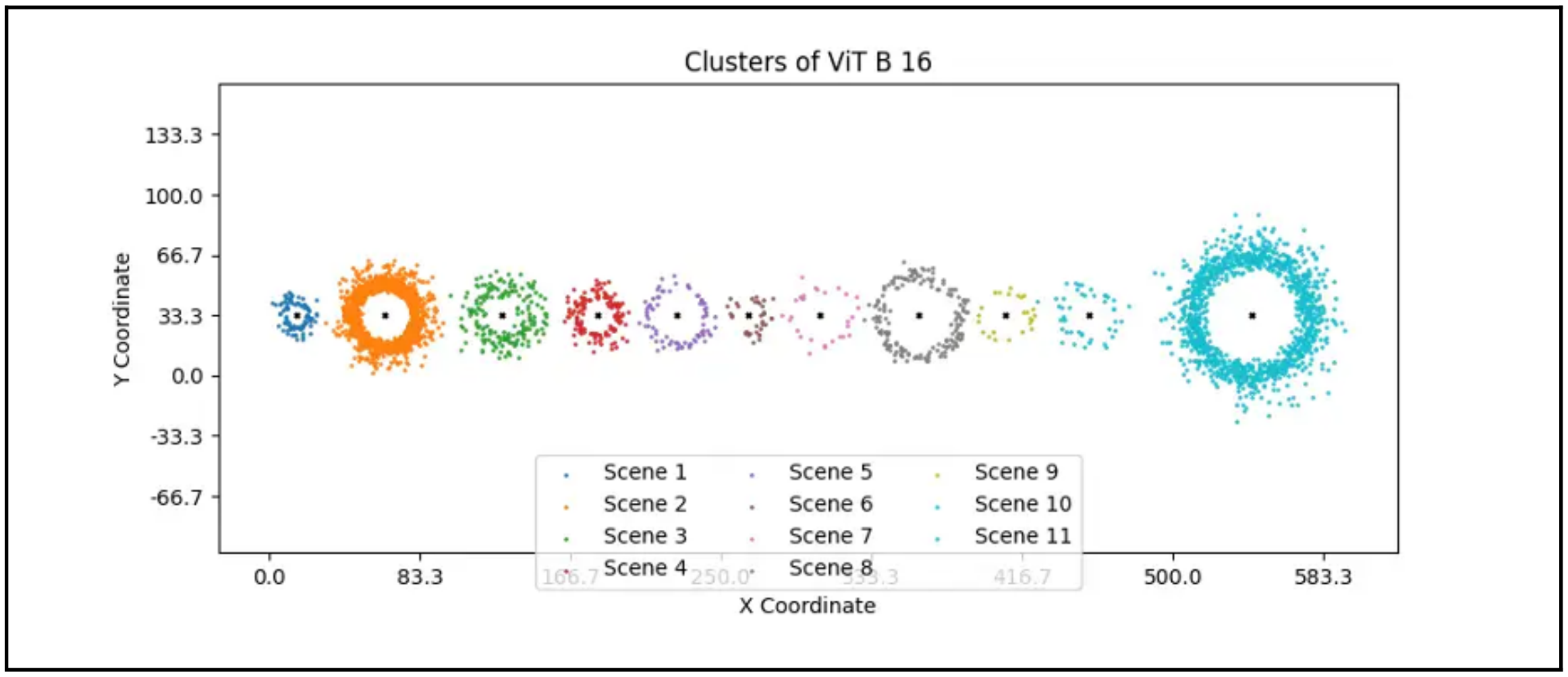

**Figure B.23.** ViT, variant B/16.

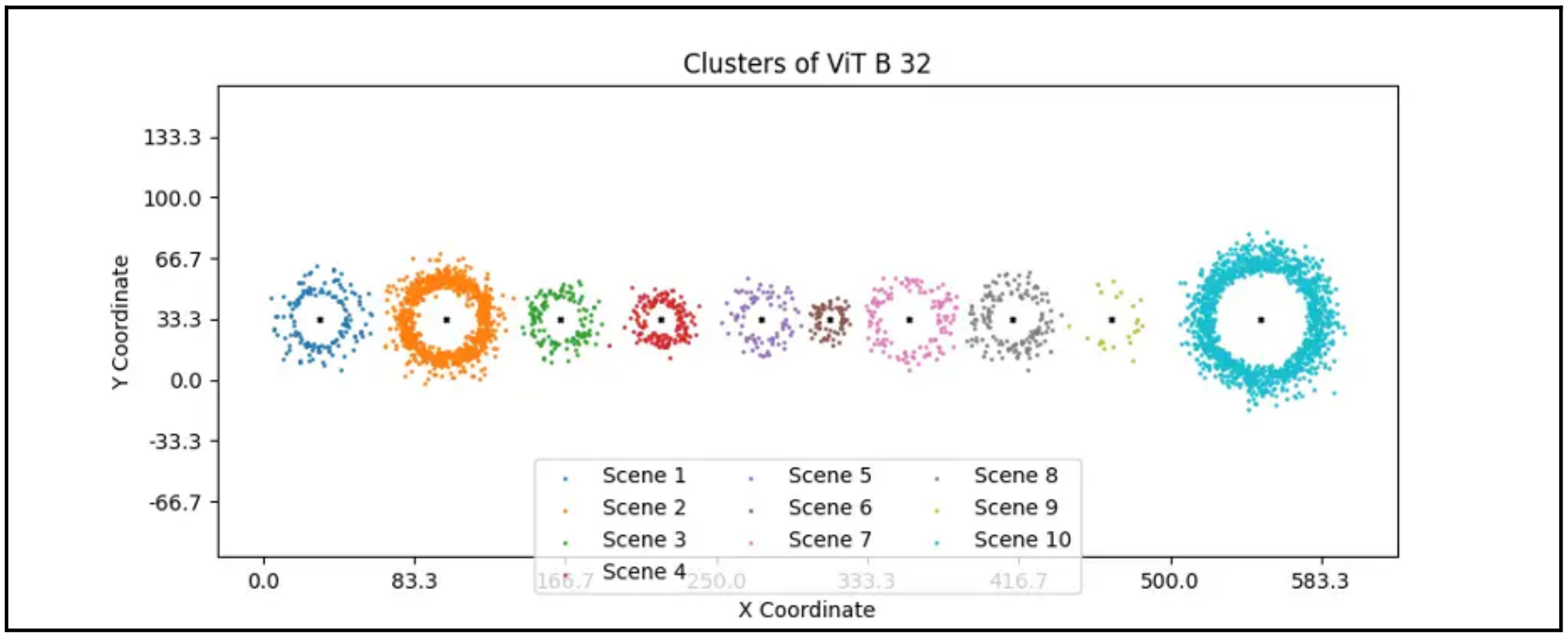

**Figure B.24.** ViT, variant B/32.

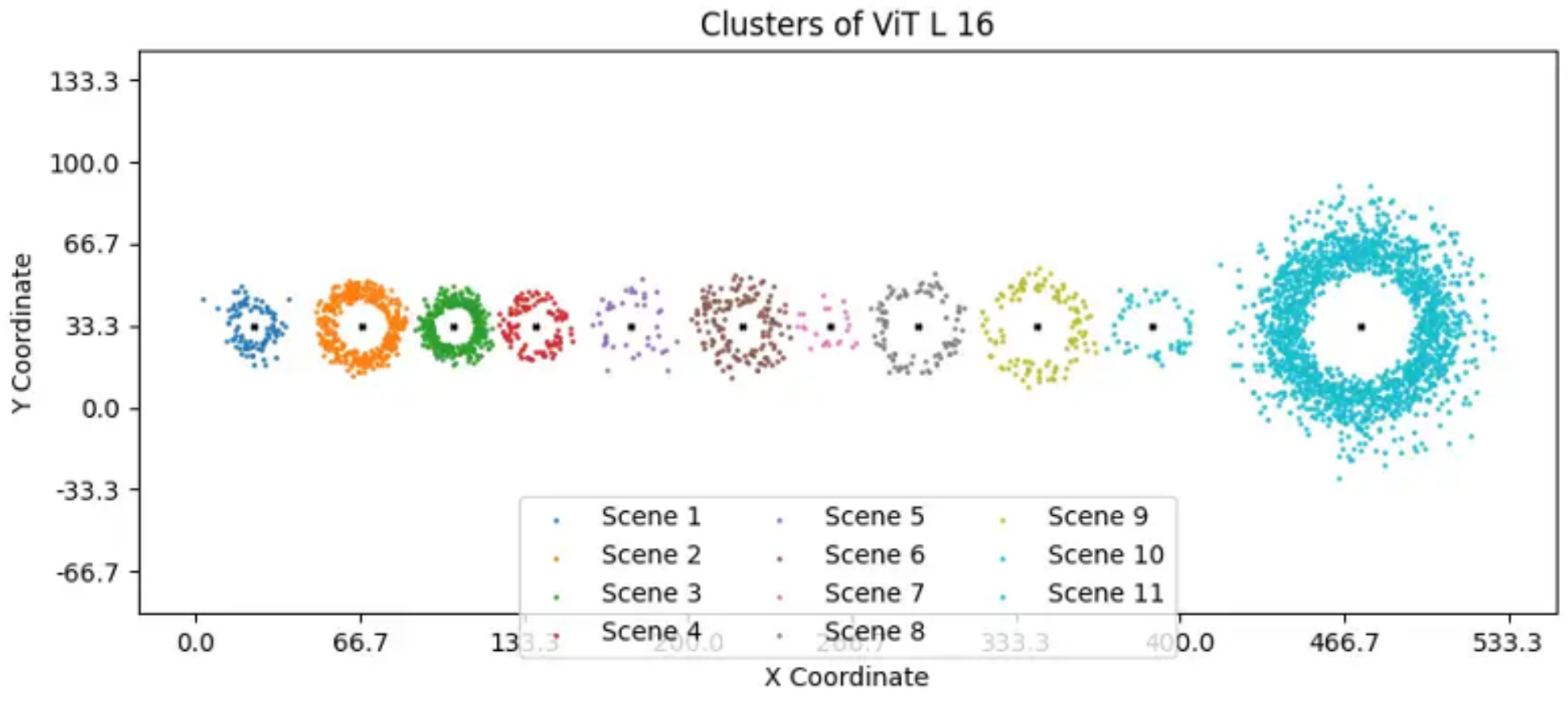

**Figure B.25.** ViT, variant L/16.

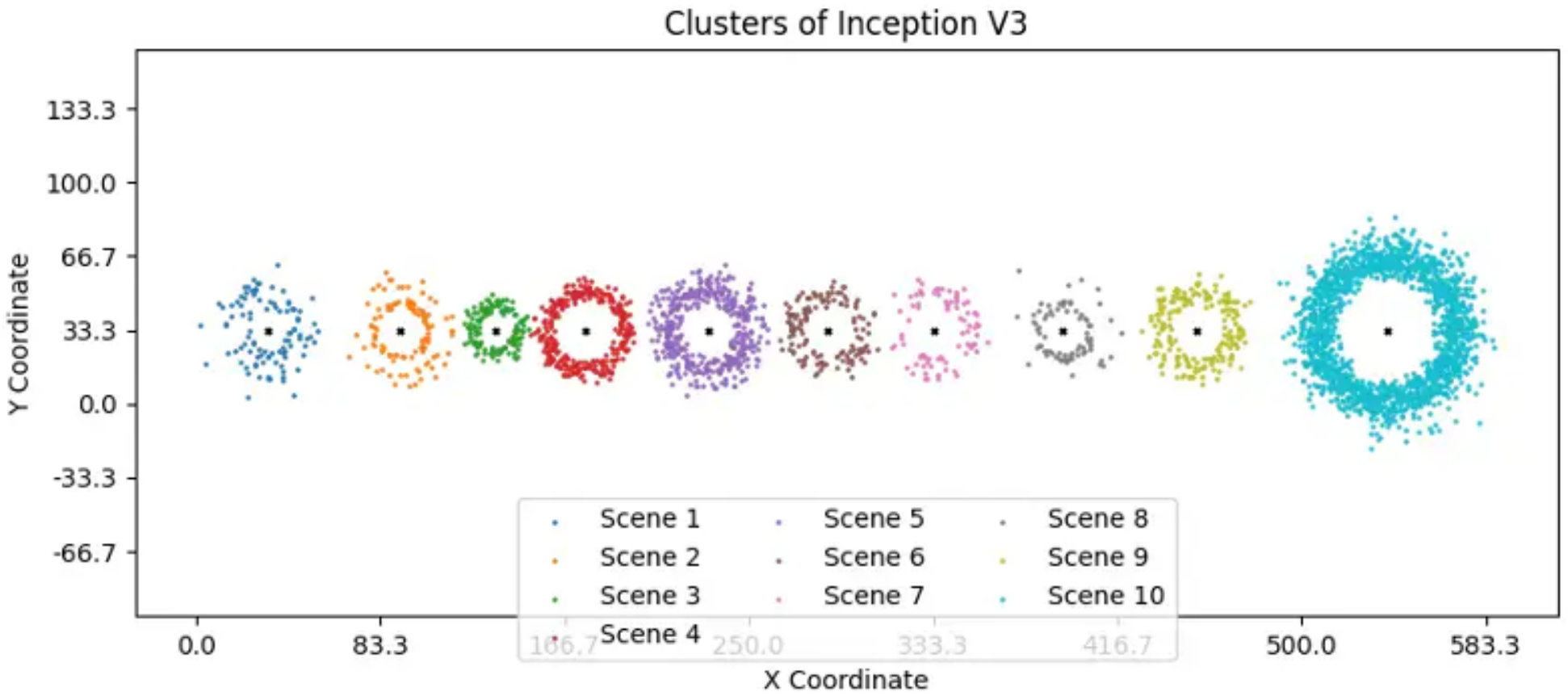

Illustrates the failure on frames without distinctive details or colour.

**Figure B.26.** Inception, variant V3.

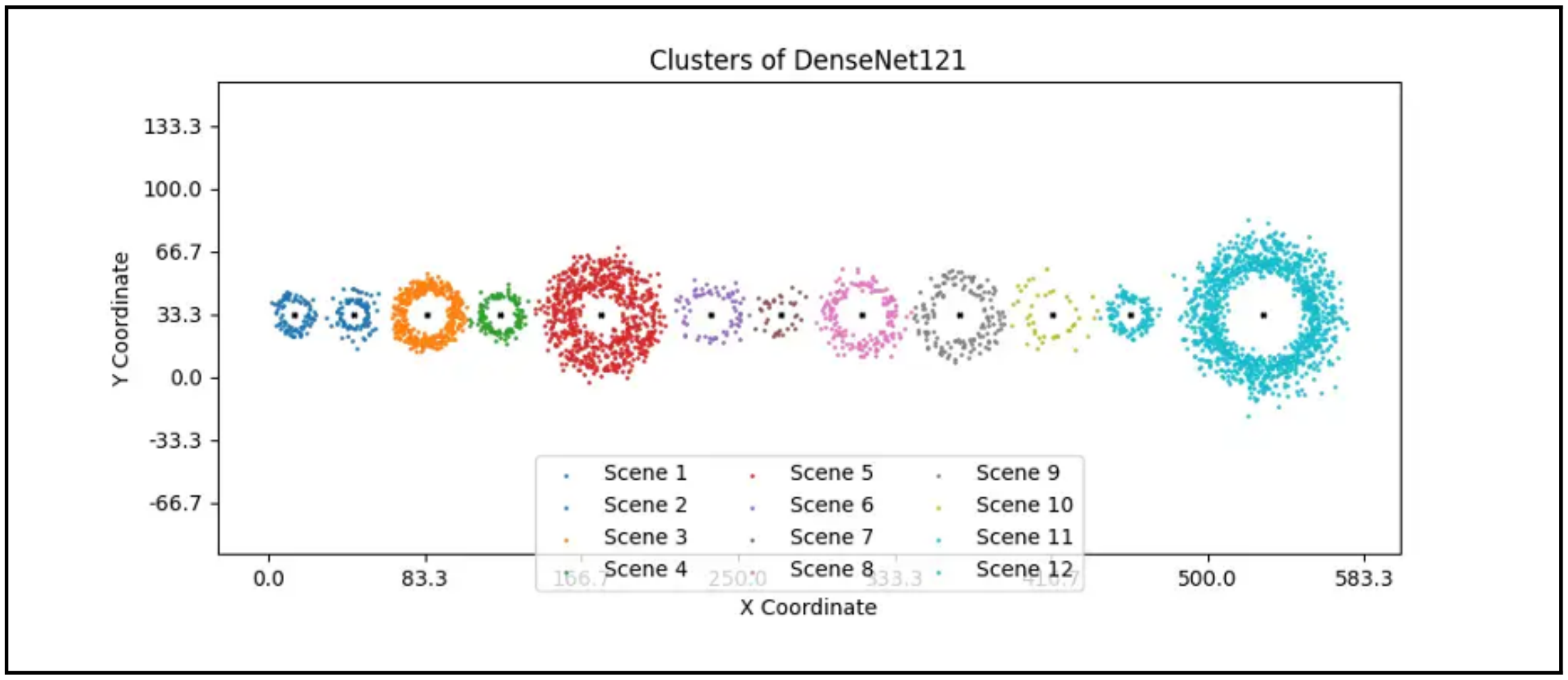

**Figure B.27.** DenseNet, variant 121.

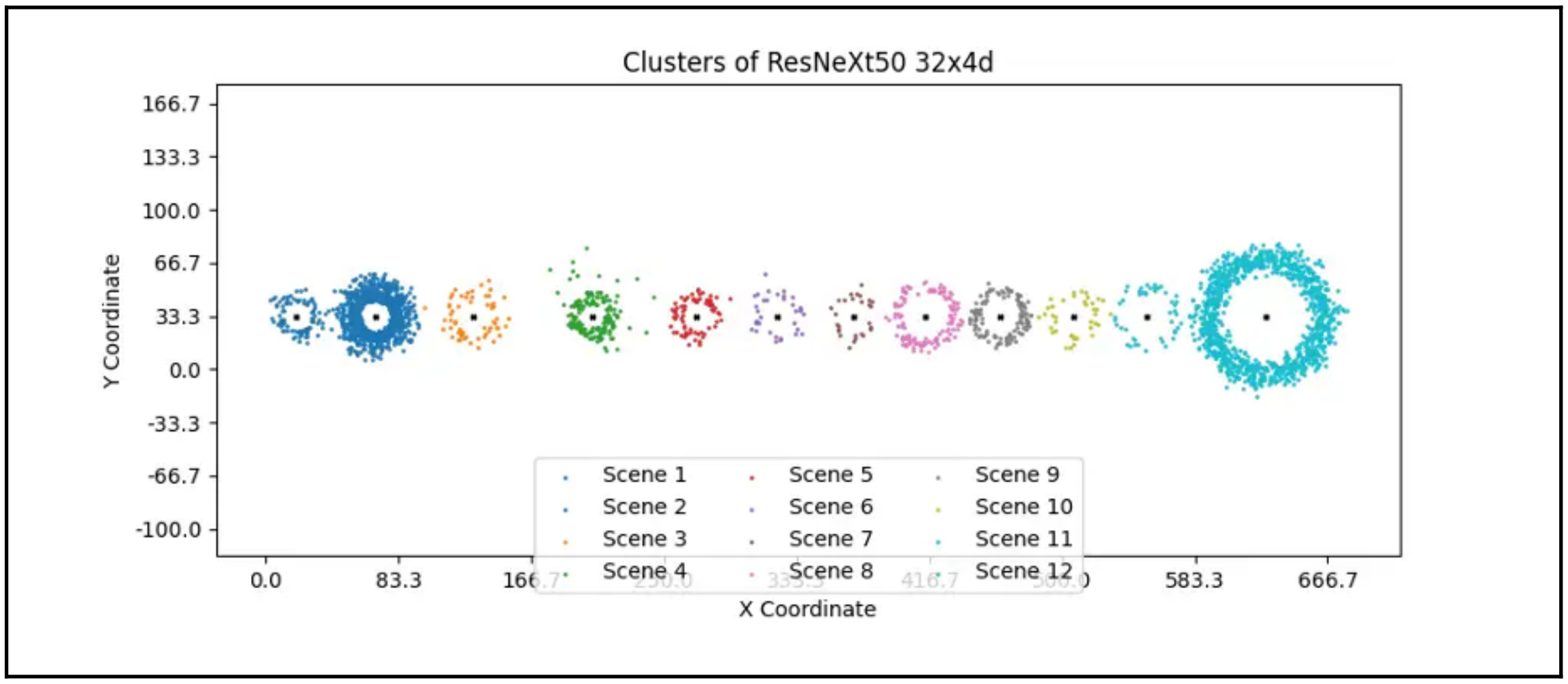

**Figure B.28.** ResNeXt, variant 50_32x4d.

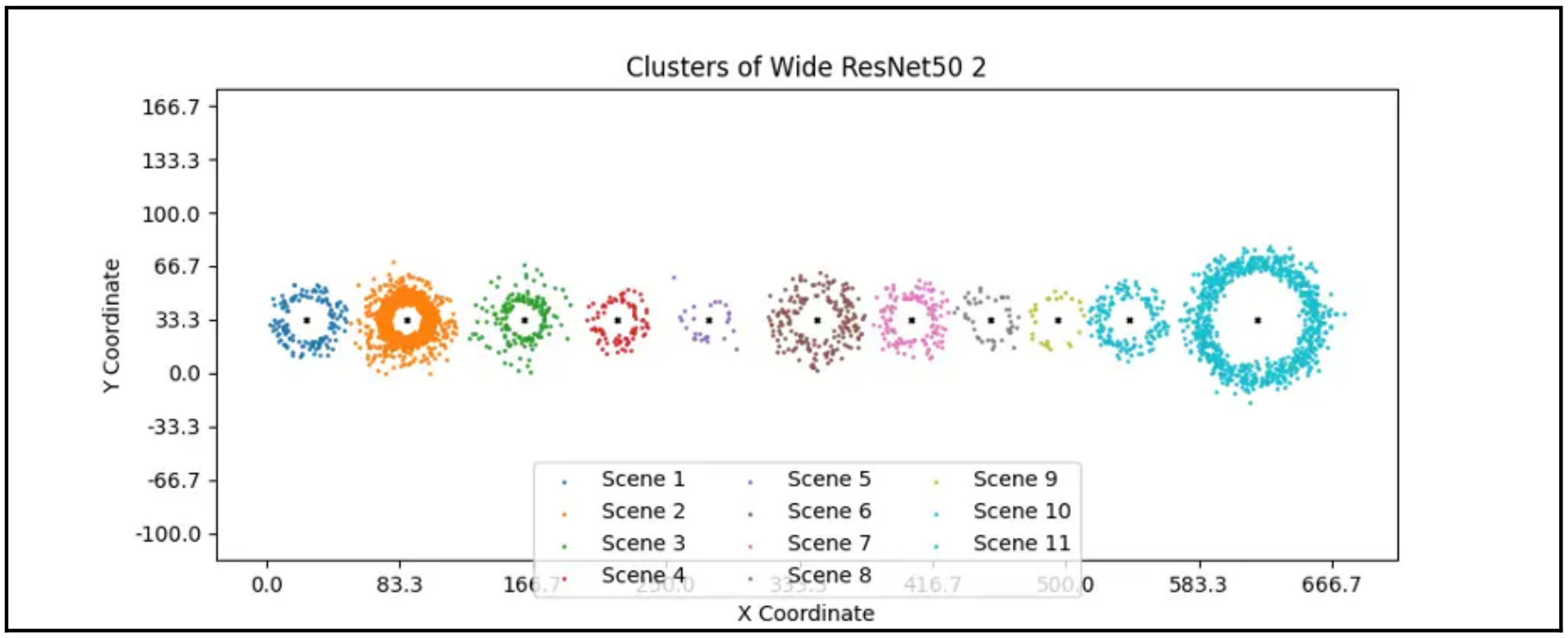

**Figure B.29.** Wide ResNet, variant 50_2.

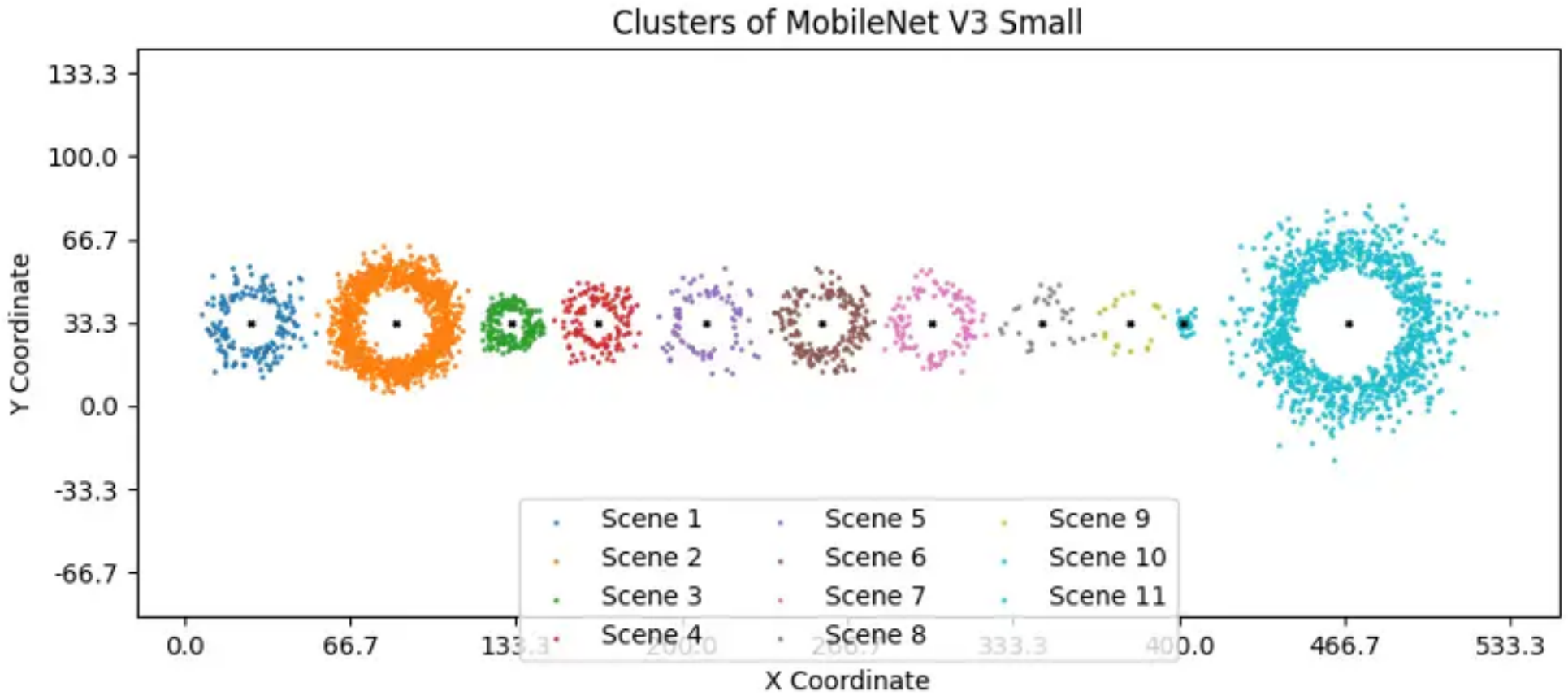

The least noise and the most detail among non-TAPe methods in our visual assessment.

**Figure B.30.** MobileNetV3, variant Small.

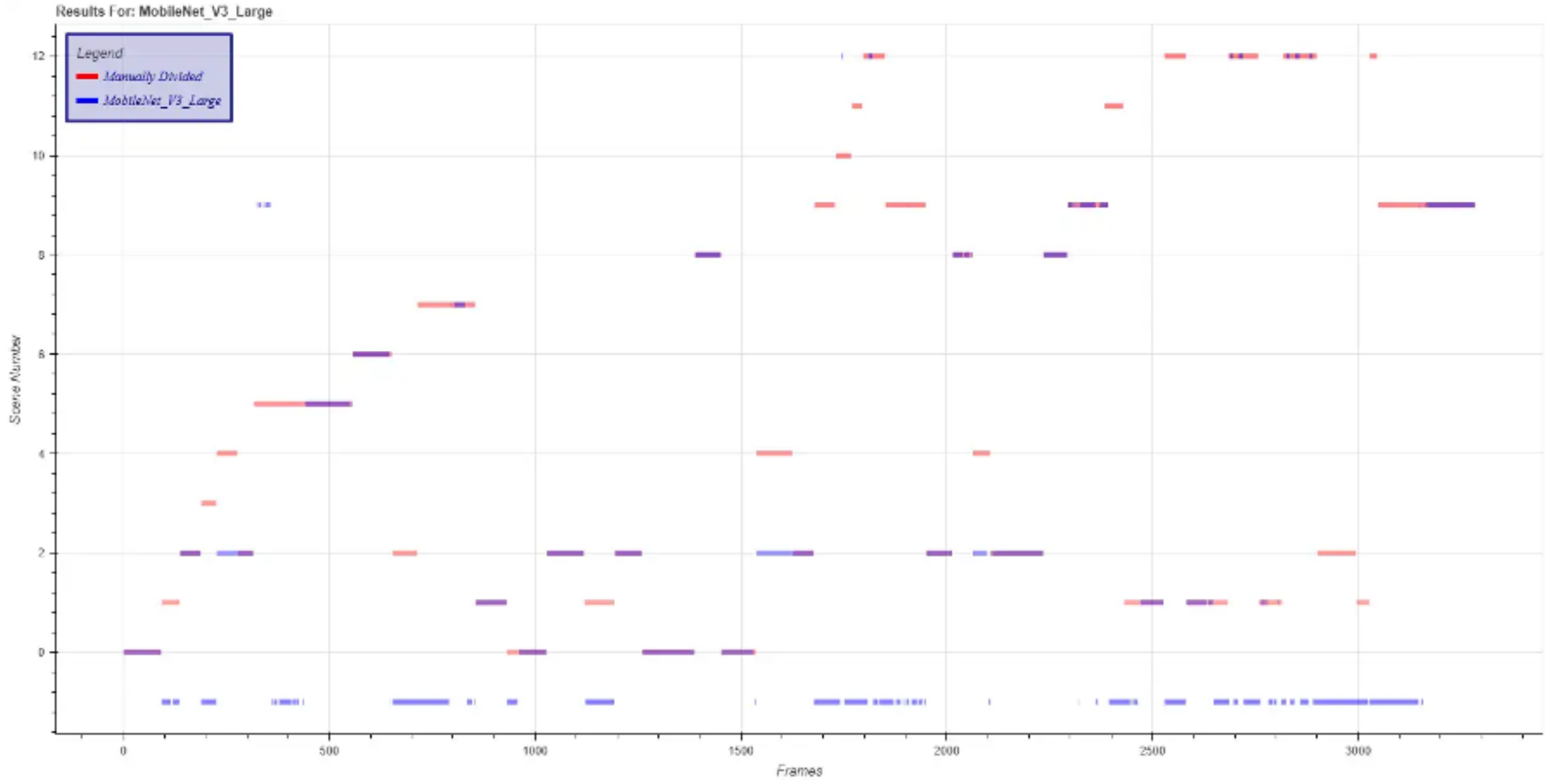

**Figure B.31.** MobileNetV3, variant Large.

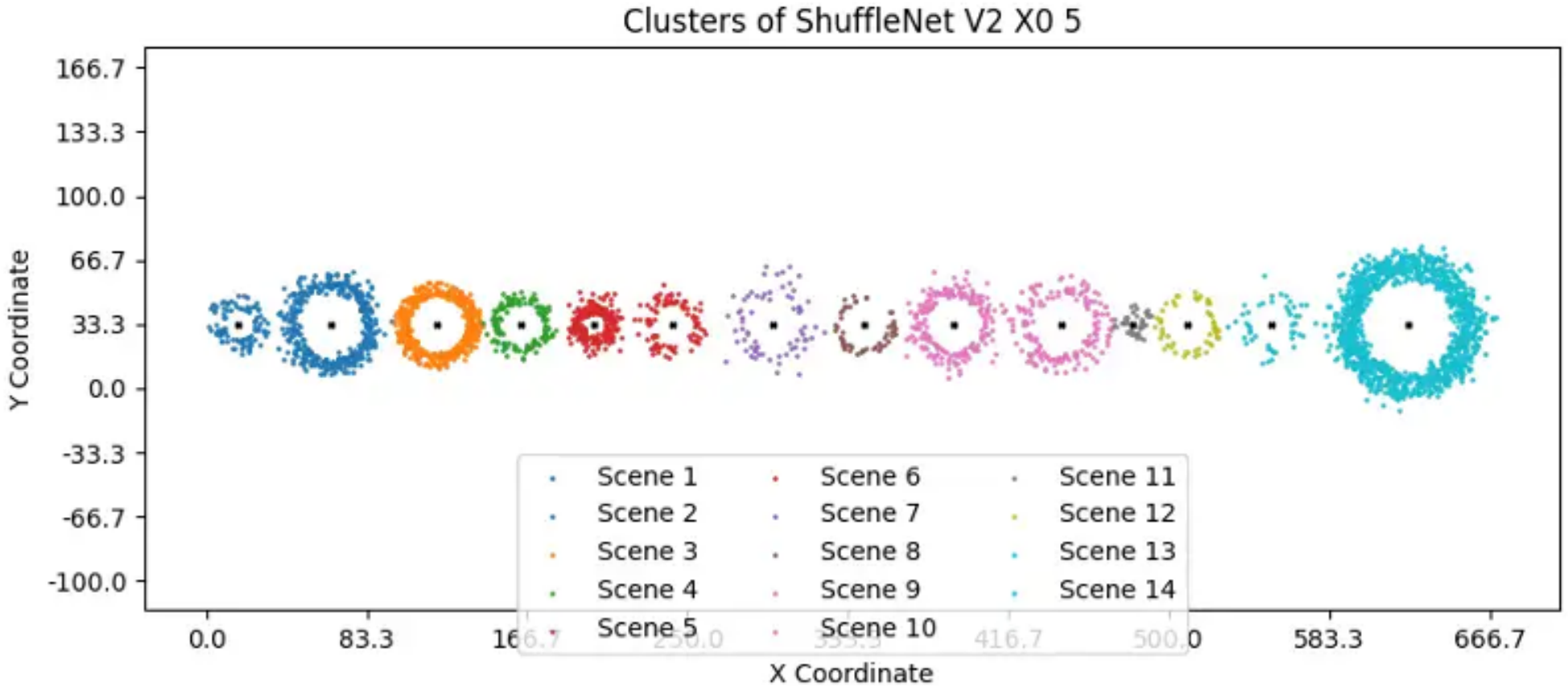

Exception to the rule "the smaller the model, the more detailed but noisier the split"; we hypothesise instability of this very small model (not tested).

**Figure B.32.** ShuffleNet V2, variant x0.5.

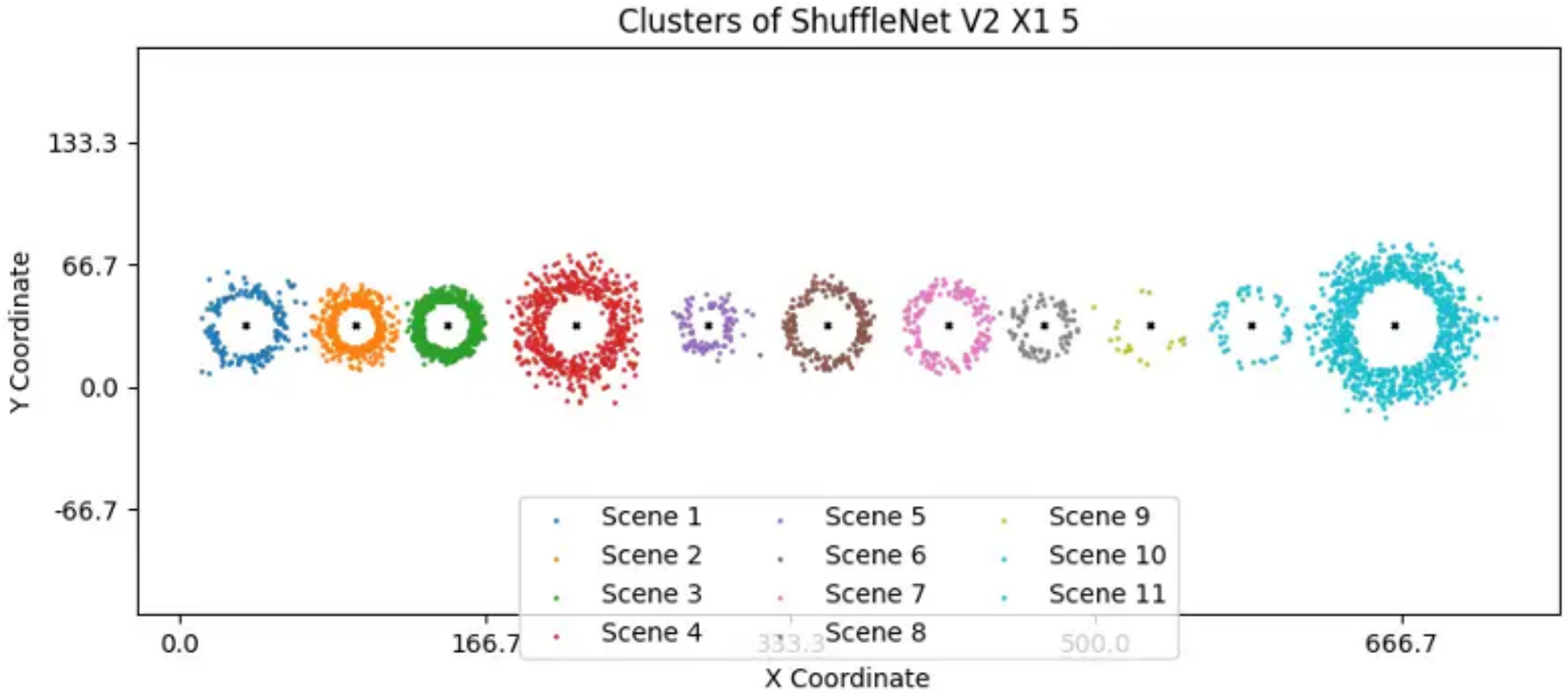

**Figure B.33.** ShuffleNet V2, variant x1.5.

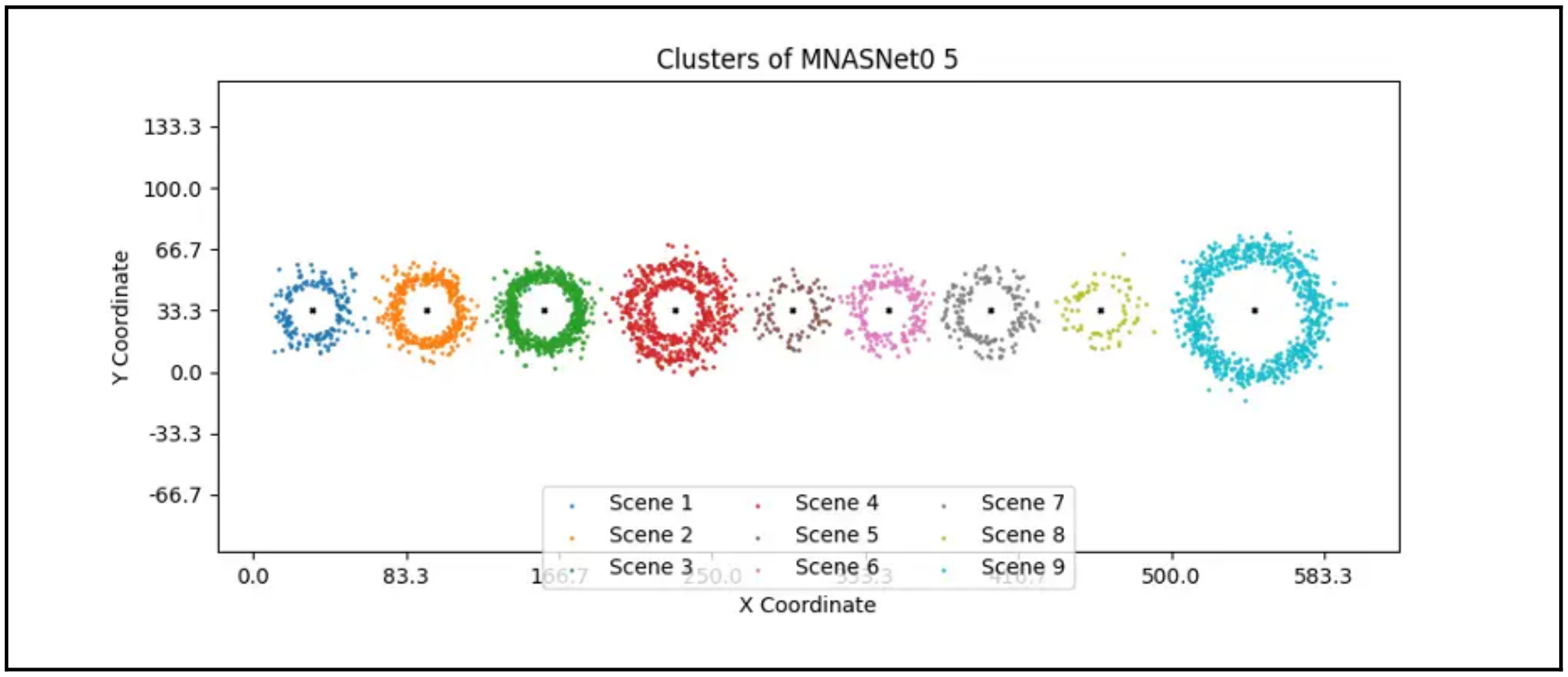

**Figure B.34.** MNASNet, variant 0.5.

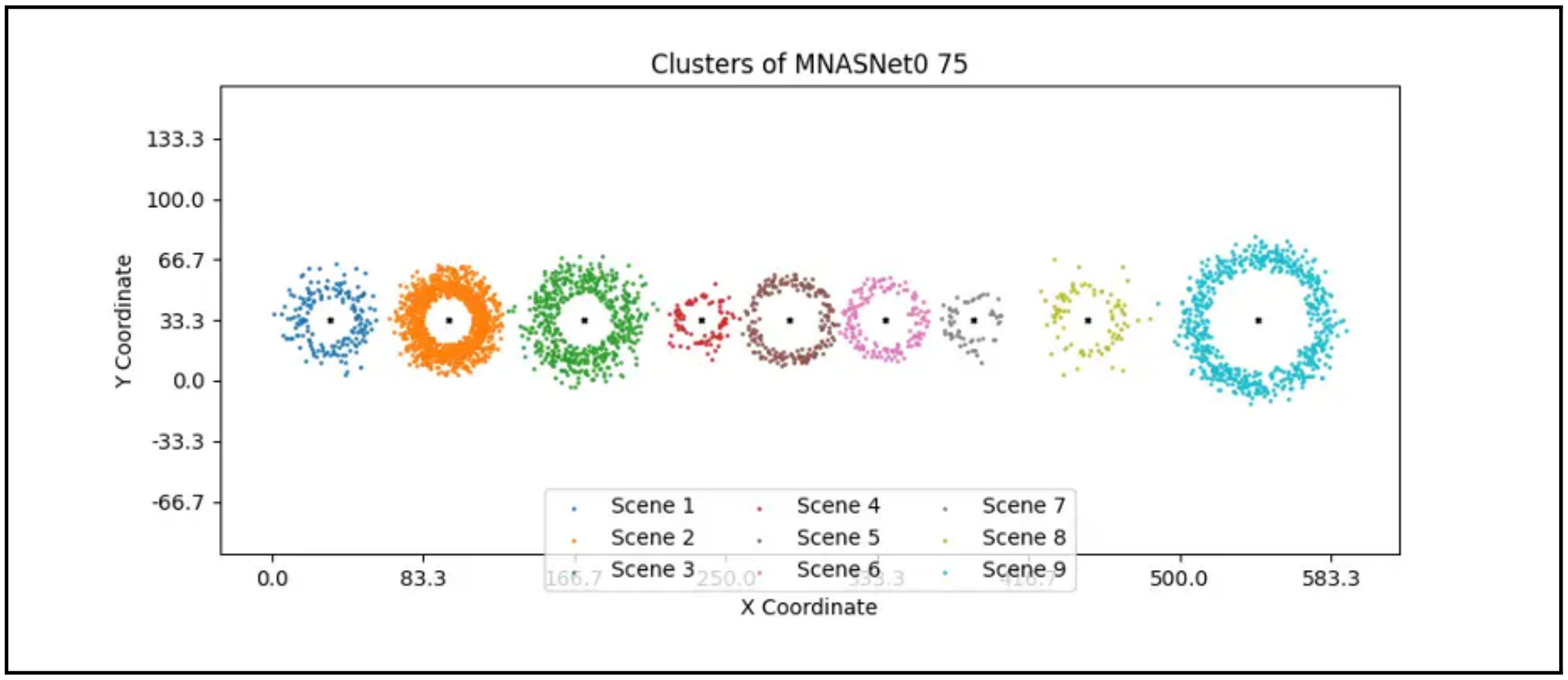

**Figure B.35.** MNASNet, variant 0.75.

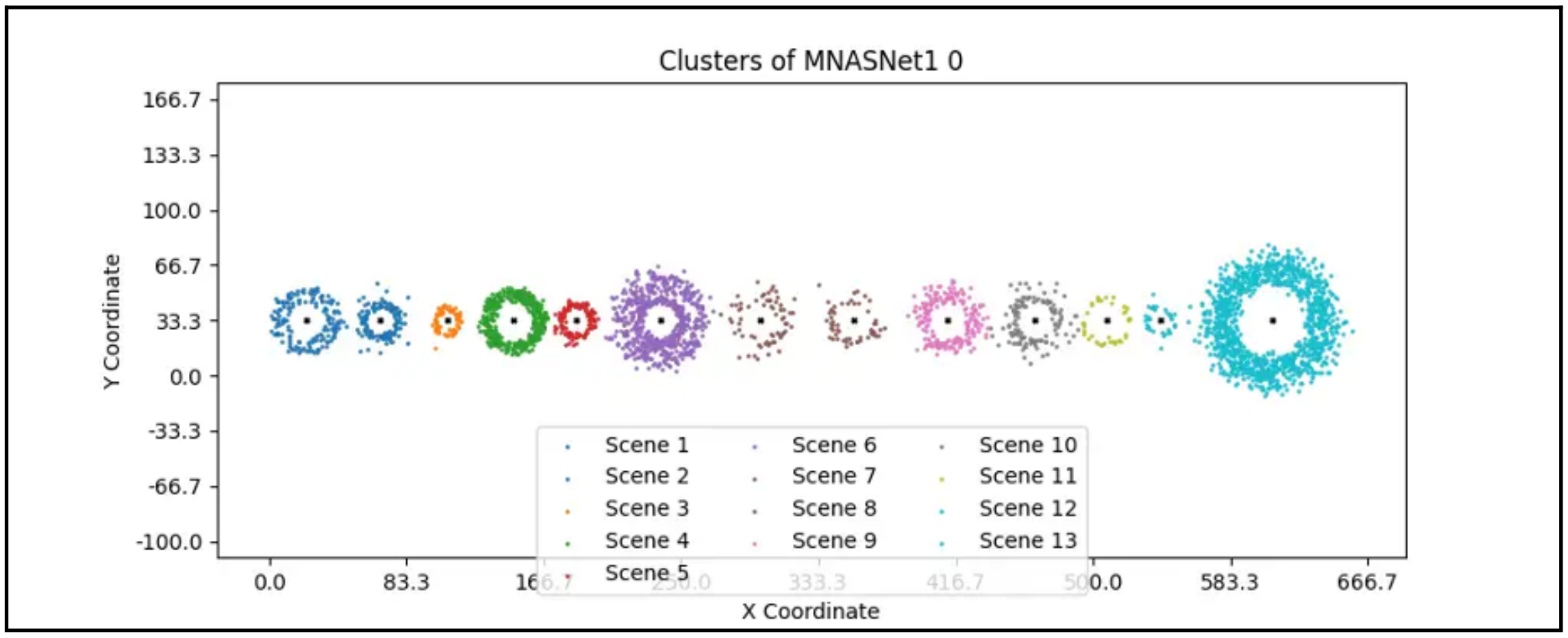

**Figure B.36.** MNASNet, variant 1.0.

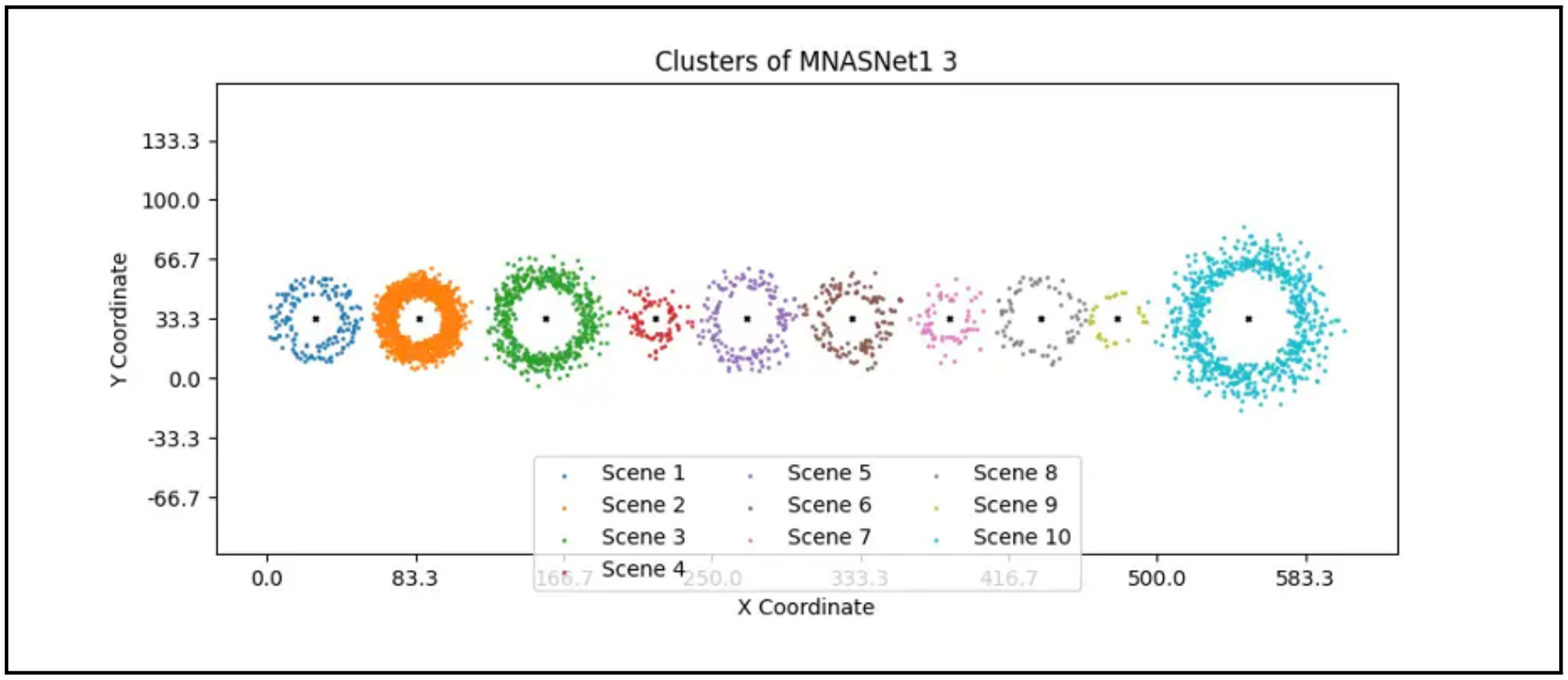

**Figure B.37.** MNASNet, variant 1.3.

## Data Availability

Per-method plots are given in Appendix B. The videos of the scene splits contain frames of a third-party film and are not published; they are available to researchers from the authors on request (tape@comexp.net).